\documentclass[letterpaper]{article} %
\usepackage[preprint]{aaai2027}  %
\usepackage[hyphens]{url}  %
\usepackage{graphicx}      %
\usepackage{natbib}        %
\usepackage{caption}       %
\usepackage{amsmath}
\usepackage{amssymb}
\usepackage{amsfonts}
\usepackage{mathtools}
\usepackage{amsthm}
\usepackage{booktabs}
\usepackage{nicefrac}
\usepackage{makecell}
\usepackage{xcolor}
\usepackage{xspace}   %

\usepackage{algorithm}
\usepackage{algorithmic}

\usepackage[capitalize,noabbrev]{cleveref}

\theoremstyle{plain}
\newtheorem{theorem}{Theorem}[section]
\newtheorem{proposition}[theorem]{Proposition}

\theoremstyle{definition}

\theoremstyle{remark}

\usepackage{colortbl}
\usepackage{bm}
\usepackage{tikz}
\usepackage{subcaption}
\usepackage[shortlabels]{enumitem}
\usepackage{bbold}

\newcommand{\mycolspace}{0pt}

\newcommand{\os}{original statistics\@\xspace}
\newcommand{\origstats}{original statistics}
\newcommand{\ie}{\textit{i.e.,}\@\xspace}
\newcommand{\eg}{\textit{e.g.,}\@\xspace}
\newcommand{\DataFreeKD}{DataFreeKD\@\xspace}

\DeclareRobustCommand\encircle[1]{\tikz[baseline=(char.base)]{\node[shape=circle,fill,inner sep=0.1pt] (char) {\textcolor{white}{#1}}}}

\newcommand{\ours}{DIET-PATE\@\xspace}
\newcommand{\oursC}{DIET-CaPC\@\xspace}
\newcommand{\ourslong}{\textbf{D}ata-free \textbf{I}nformation \textbf{E}xtraction and \textbf{T}ransfer\@\xspace}

\title{DIET-PATE: PATE without Public In-Distribution Data\\for Centralized and Distributed Private Learning}

\author{
    Michel Meintz\textsuperscript{\rm 1},
    Adam Dziedzic\textsuperscript{\rm 1},
    Franziska Boenisch\textsuperscript{\rm 2,3,4,}\thanks{Work was done at CISPA.}
}
\affiliations{
    \textsuperscript{\rm 1}CISPA Helmholtz Center for Information Security\\
    \textsuperscript{\rm 2}TU Munich,
    \textsuperscript{\rm 3}Fraunhofer AISEC,
    \textsuperscript{\rm 4}Munich Center for Machine Learning\\
    michel.meintz@cispa.de, adam.dziedzic@cispa.de, franziska.boenisch@tum.de
}
\begin{document}

\maketitle

\begin{abstract}
PATE (Private Aggregation of Teacher Ensembles) is a canonical framework for differentially private learning, but it depends on unlabeled public data from the same distribution as the private training data. This requirement is often unrealistic in sensitive domains and limits the applicability of PATE in distributed collaborative learning. To solve the problem, we introduce the \ours framework that removes this assumption on public in-distribution data. Therefore, it jointly leverages (1) programmatically generated synthetic data to pretrain teachers and student without consuming privacy budget, and (2) data-free knowledge distillation to mitigate the covariate shift when transferring knowledge using out-of-distribution synthetic queries. Furthermore, we show that our approach seamlessly extends to CaPC (Confidential and Private Collaborative) learning, where only PATE can be used to provide privacy guarantees since teacher models are trained by different entities and exchange knowledge only via labels. Therefore, we propose \oursC, which replaces CaPC’s encrypted private queries with non-private synthetic queries and trains a single shared student model from privately aggregated labels. This removes the main computational bottleneck of private inference in CaPC while preserving PATE-style differential privacy guarantees. Together, \ours and \oursC make PATE-based private learning practical without public in-distribution data.

\end{abstract}

\begin{links}
    \link{Code}{github.com/sprintml/diet-pate}
    \link{Initial version}{openreview.net/forum?id=cRe2jt60EC}
\end{links}

\section{Introduction}
Privacy is crucial in machine learning since large amounts of potentially sensitive data are used to train models. The PATE algorithm~\citep{paper_pate1, papernot2018scalable} is one of the canonical algorithms to obtain privacy-preserving machine learning. PATE transfers the knowledge from a private teacher ensemble to a student model via a privacy-preserving labeling of public data. By limiting the impact of a given teacher on a final label and adding noise to the aggregated labels from the ensemble, PATE establishes rigorous $(\varepsilon, \delta)$-differential privacy (DP) guarantees~\citep{paper_differential_privacy}.

However, its reliance on public data from the same distribution is a fundamental limitation of PATE that has often been criticized~\citep{dp-cgan_2019_CVPRW,paper_yoon2018pategan}. It has also prevented PATE's application in sensitive domains, such as medicine, where public data is usually unavailable. In this work, we propose a solution to overcome this limitation. To eliminate the dependence of PATE on public data, we introduce \ours for \ourslong. Our method leverages two recent advances in data generation and knowledge transfer, which individually provide marginal gains, as we demonstrate in the empirical section. However, when combined, they deliver significant improvements through their synergy.

The first key ingredient in \ours is \textit{programmatically generated} synthetic data, \ie abstract geometric and color patterns (see \Cref{fig:example_data}). Such data is generated by using a collection of large-scale procedural image programs~\citep{baradad2022procedural}. We use this data to pretrain the teacher models and the student, as well as to transfer the knowledge between them. The advantage of using programmatically generated data for pretraining is that it lets the models learn generic features without consuming the privacy budget of the private data~\citep{sander2024differentially,tang2023differentially,yu2024vip}. This allows the full privacy budget to be used for teaching the models the specific features of the private data, maximizing its impact. Using the same programmatically generated data from pretraining to also transfer knowledge to the student removes PATE's need for public data. However, this introduces a distribution shift as the teachers are trained on private data. 

To overcome the distribution shift, we identify the second key ingredient in our \ours, namely a data-free knowledge distillation (\DataFreeKD). \citet{paper_noise_free_KD} showed that the key limitation of distillation with data from a different distribution than the teacher's training set is the covariate shift in the distribution of hidden layer activations of the teacher model. They proposed to effectively reduce the covariate shift by using the current statistics instead of \origstats{} of the training data in the teacher’s batch normalization layers. Applying \DataFreeKD  together with the programmatically generated data to PATE opens a new way to perform a private knowledge distillation without any need for public data from the same domain.

Our \ours seamlessly extends to a distributed setting, where each teacher is trained by a different party. Therefore, it can be integrated into the CaPC (Confidential and Private Collaborative) learning framework~\citep{capc2021iclr}, an extension of standard PATE. Note that in this distributed setting, only PATE and our \ours can be used to protect privacy, while the other canonical privacy framework for machine learning, namely DP-SGD~\citep{abadi2016deep}, is not applicable because the collaborating parties exchange only \textit{labels} and no gradients. 

More concretely, in CaPC, a distributed network of parties improve their local models by querying each other's teachers in the PATE style. However, CaPC has two bottlenecks. The first is resource-intensive private inference~\citep{boemer2020mp2ml, zhang2025cipherprune} on \textit{encrypted} private samples. The second one is that teachers improve only their own models while consuming a part of the joint privacy budget. This yields modest gains for several models rather than one strong model.

We demonstrate that our \oursC, the distributed version of \ours combined with CaPC, effectively eliminates these bottlenecks. First, by leveraging the synthetic data, we replace the costly private inference on encrypted data with the orders of magnitude faster standard inference. 
Second, since the query data is now synthetic---rather than private data from the individual parties as in CaPC---the queries and the labels from the ensemble can be publicly released.
Using this data, a joint student model for all parties can be trained leveraging the entire privacy budget, instead of splitting it across local models. Thus, our \oursC simultaneously improves efficiency and performance for all the collaborating parties.

In summary, we make the following contributions:
\begin{enumerate}
\item We introduce the \ours framework that eliminates the dependence of the canonical PATE framework on the availability of public data from the same distribution as the teacher models' private training data.
\item We show a synergy between the \textit{programmatically generated data}, which we use to pretrain a student and teachers as well as transfer teachers' knowledge, and \textit{data-free distillation} that aligns the activation distributions in private teacher ensemble during knowledge extraction.
\item We develop \oursC, which combines \ours and CaPC in the distributed setting: \oursC improves efficiency, by removing the need for costly private inference, and enables creation of a shared student model that simultaneously provides substantially higher performance for all collaborating parties rather than only partially improving the performance of their local models.
\item We conduct extensive empirical evaluations, demonstrating the effectiveness of \ours and \oursC for central and distributed differentially private machine learning, respectively.
\end{enumerate}

\section{Background and Related Work}

\begin{figure*}[t]
    \centering
    \includegraphics[width = 0.7\linewidth]{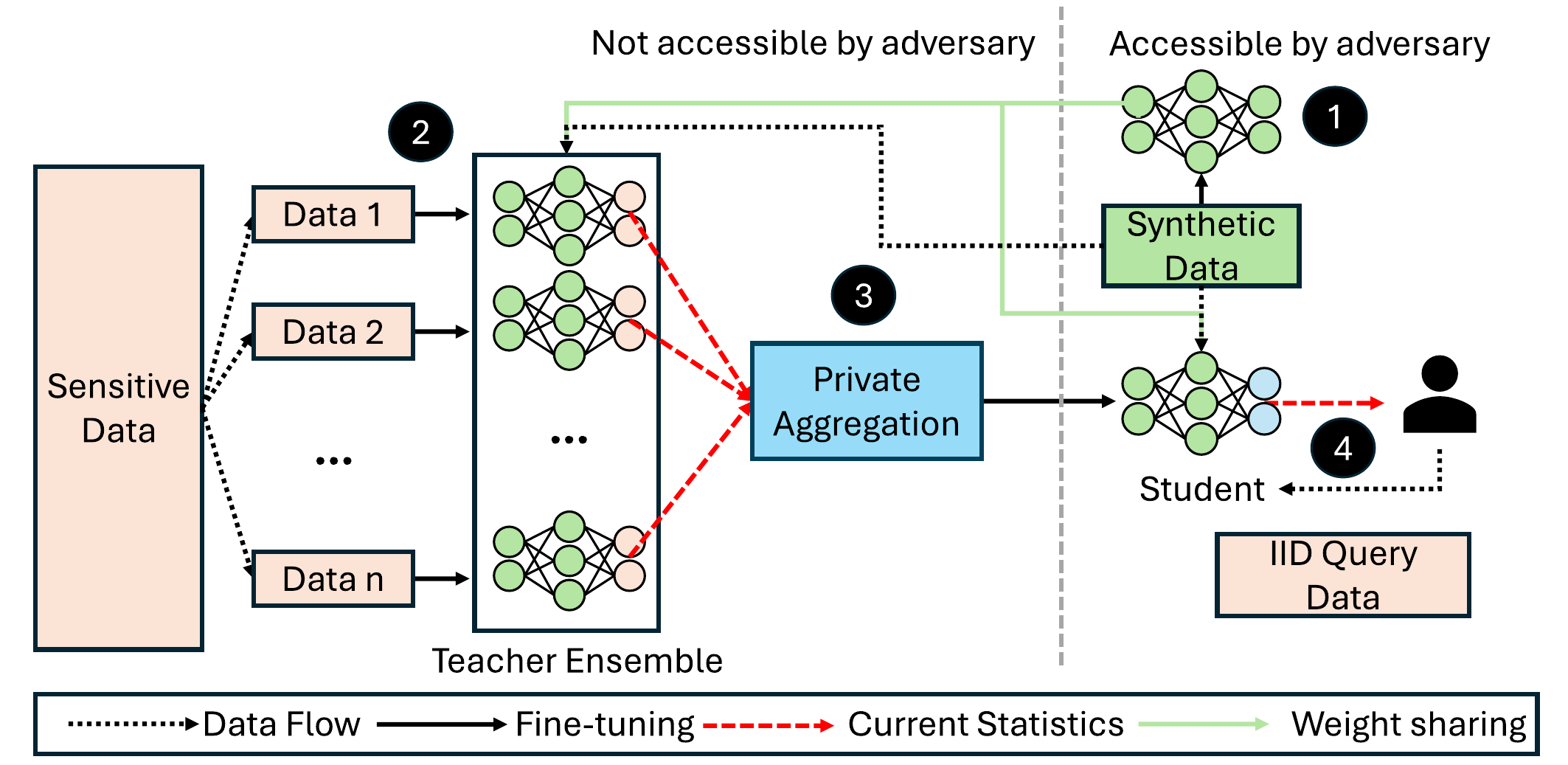} 
    \caption{\text{Overview of \ours.} \encircle{1} A model is pretrained on programmatically generated data. The model is distributed to all teachers and the student (green lines). \encircle{2} Only teachers are fine-tuned on disjoint subsets of the sensitive data. \encircle{3} A student model is trained on synthetic data via the data-free private knowledge transfer and the aggregated teacher votes. This step utilizes the batch normalization layers in the teachers and the student to mitigate the covariate shift. \encircle{4} The student can be queried with in-distribution data using the current statistics.}
    \label{fig:method_framework}
\end{figure*}

\textbf{Differential Privacy (DP)}~\citep{paper_differential_privacy,dwork2006calibrating} is a mathematical framework that provides theoretical upper bounds on the privacy leakage that is incurred by running a randomized algorithm, such as training a model, on private data. Intuitively, DP ensures that no individual's data point significantly impacts the outcome of a computation. We provide additional information in \Cref{app:DP}. 

\textbf{PATE.} \emph{Private Aggregation of Teacher Ensembles} (PATE)~\citep{paper_pate1, papernot2018scalable} achieves DP by post-processing the outputs of an ensemble of models trained on disjoint private data. When queried on unlabeled public data, each teacher votes for a label, and the votes are aggregated in a histogram. With the Confident-GaussianNoisyMax (Confident-GNMax) mechanism~\citep{papernot2018scalable} a query is answered only if the noisy plurality vote exceeds a threshold $T$. The label is then returned as the noisy argmax, otherwise it is rejected. As an outcome from PATE, a public student model is trained on the public data points with their corresponding noisy labels returned by the teacher ensemble. The privacy guarantees (i.e., a bound on $\varepsilon$) are computed with RDP~\citep{mironov2017renyi}.  We provide an extended background of PATE in \Cref{app:PATE}. The key limitation of PATE is its dependence on public samples from the same distribution as the teacher's training data, which we overcome in this work.

\textbf{Confidential and Private Collaboration (CaPC).} The PATE algorithm was subsequently extended to the CaPC (Confidential and Private Collaborative) learning framework~\citep{capc2021iclr}, where a distributed set of teachers exchange the model predictions in the PATE style to improve their own local models. In CaPC (shown in \Cref{fig:capc_protocol}), a given participant $Q$ encrypts a new unlabeled private example and sends it to all other collaborating parties, which in this case act like teachers in PATE; subsequently each of the teachers runs private inference on the encrypted example $\hat{x}$. The private inference~\citep{boemer2020mp2ml} is the most expensive part of CaPC, where cryptographic techniques are used to perform an encrypted forward pass through a neural network. This approach limits CaPC to small models due to these methods' computational complexity. The encrypted logits are then aggregated within MPC into a histogram, noise is added for DP, and the resulting label is returned to $Q$. We refer to \Cref{app:CaPC} for an extended background on CaPC. Our \oursC method enables us to create collaborative learning with a \textit{standard inference} instead of the orders of magnitude more expensive \textit{private inference} and to train a shared student model instead of only partially improving the separate models in each collaborating party. Additionally, without the heavy cryptographic operations for private inference, our \oursC caters to much more diverse and larger models, thus opening the PATE-based collaborative learning to more complex problems.

\paragraph{Relation to DP-SGD and DP-FL.}
The differentially private stochastic gradient descent (DP-SGD)~\citep{abadi2016deep} is a highly effective mechanism when a trusted trainer can pool all data, see \Cref{app:dpsgd}, or when parties can participate in \textit{gradient-based} federated optimization~\citep{brendan2018learning_dpfl}. Our work addresses a different model: PATE/CaPC-style collaboration, where privacy is enforced on aggregated \textit{predictions}, \ie labels, and parties cannot reveal raw data, gradients, or model updates. Applying DP-SGD in this setting would require changing the collaboration interface and trust assumptions to allow gradient exchange. In contrast, our goal is to preserve the label-only aggregation interface of PATE and CaPC while removing PATE's limitation.

\begin{figure}[t]
    \centering
    \rotatebox[origin=c]{0}{\includegraphics[width=1.0\linewidth]{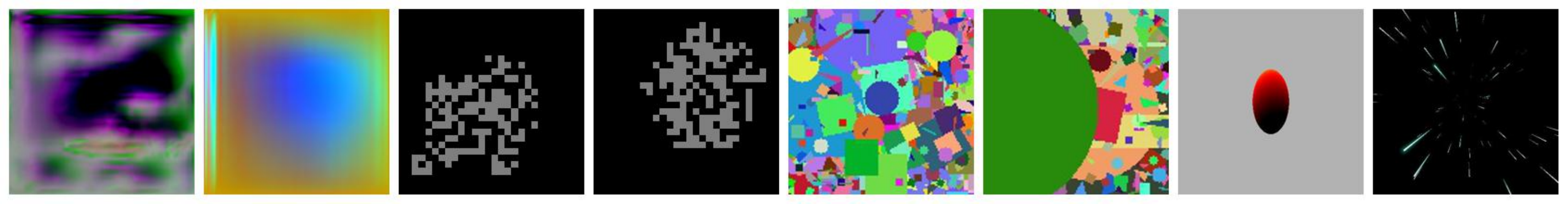}}
    \caption{\textbf{Examples of programmatically generated data.} From left to right, StyleGAN-oriented, FractalDB, Dead Leaves mixed and Shaders21k Mixup, two examples per dataset are shown.}
    \label{fig:example_data}
\end{figure}

\textbf{Programmatically Generated Data.} Programmatically generated data are synthetic images created via procedural image programs~\citep{baradad2022procedural}. The generated outputs are systematically varied by modifying attributes such as color, size and combinations of shapes. Crucially, these generation programs can produce vast numbers of images far exceeding what can be manually created or collected, making scalability a defining advantage of programmatically generated data. From the privacy perspective, since no real-world samples are used in the process, the data does not incur any privacy leakage. We provide visual examples in \Cref{fig:example_data} and \Cref{fig:data_full}.

\textbf{Knowledge Distillation (KD).} 
Knowledge Distillation is the process of transferring knowledge from one model, called teacher, to another, the student. This strategy, mainly utilized to compress a large teacher model~\citep{paper_Bucila2006ModelCompression}, originally uses the teacher's training data~\citep{hinton2015distillingknowledgeneuralnetworkKD}, which can lead to privacy risks. Standard KD trains the student on the teacher's softmax distribution, which provides richer signal than hard labels. Instead of using the teacher's training data, \citet{paper_noise_free_KD} propose \textit{data-free knowledge distillation} using Gaussian noise. However, utilizing Gaussian noise to transfer knowledge from one model to another poses challenges, due to the shift in the inner activations of the neurons, caused by the unknown data. Overall, the paper distinguishes between \textbf{1) current statistics}, \ie the BatchNorm mean and variance are computed dynamically from the current mini-batch of data, \eg the Gaussian noise; and \textbf{2) \os} where the mean and variance were aggregated over the original training dataset. \citet{paper_noise_free_KD} show that the covariate shift can be mitigated by adjusting the batch norm layers~\citep{paper_batchnorm_layers} and using the statistics of the current mini-batch during knowledge distillation.

\section{Our \ours Framework}
\label{sec:method}

\begin{figure*}[t]
    \begin{center}
    \includegraphics[width=0.7\linewidth]{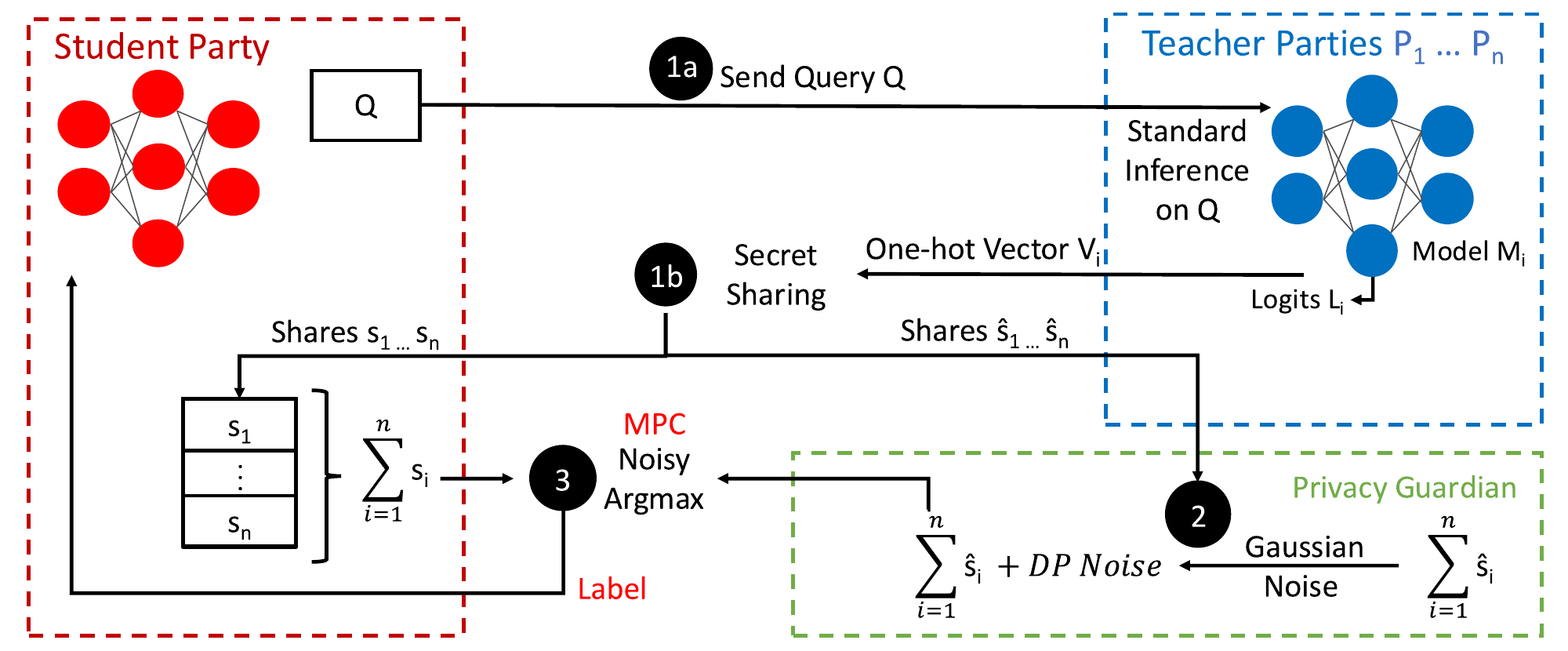}
    \caption{\text{\oursC Protocol.} \encircle{1a} A programmatically generated new sample $Q$ is sent to all answering parties $\mathcal{P}_i$, where $i \in [n]$. Each $\mathcal{P}_i$ runs standard inference on its model $\mathcal{M}_i$ and outputs (unencrypted) logits $\bm L_i$. We compute the one-hot vector $\bm V_i$ of the logits $\bm L_i$. \encircle{1b} Each answering party $\mathcal{P}_i$ generates secret shares of the one-hot vectors $\bm V_i$, distributing $\bm s_i$ to the student party and $\hat{\bm s}_i$ to the privacy guardian. \encircle{~2~} The privacy guardian sums  $\hat {\bm s}_i$ from each $\mathcal{P}_i$ and adds Gaussian noise for DP. The student party sums $\bm s_i$ from each teacher party $\mathcal{P}_i$. \encircle{~3~} The privacy guardian and the student party run Yao's garbled circuit, which implements Confident-GNMax, to obtain the argmax of the added shares from the student party and the noisy shares from the privacy guardian. Note that the added one-hot vectors $\bm V_i$ form a histogram. The label is returned to the student party.}
    \label{fig:diet-capc}
    \end{center}

\end{figure*}

The \ours framework combines the strengths of the PATE approach with programmatically generated data and data-free distillation. Our method comprises four stages, as illustrated in \Cref{fig:method_framework}:

\encircle{1} \textbf{Initialization:} In the first stage, the teacher models and the student model are initialized with the same weights. Therefore, we pretrain a single model on programmatically generated datasets  using SimCLR~\citep{chen2020simple}, leveraging the diversity and scalability of this data. The pretrained model is then used to initialize all teachers and the student. 

\encircle{2} \textbf{Teacher Fine-Tuning:} Here, we partition the sensitive data into non-overlapping subsets, where each subset is used to fine-tune only the last layer of an individual teacher model. 

\encircle{3} \textbf{Private Label Aggregation and Student Fine-Tuning:} In the third stage, we use synthetic samples and infer them through the teacher ensemble. The inference on the synthetic samples leads to a covariate shift in the models, which we mitigate by using the \textbf{current statistics}~\citep{paper_noise_free_KD}. The current-statistics step changes the teachers' votes but not the per-teacher sensitivity, incurring no additional privacy cost. Following PATE~\citep{papernot2018scalable}, we aggregate the teacher votes in a histogram, apply Confident-GNMax and return a label. The student is then fine-tuned on the synthetic samples and the labels obtained from the teacher ensemble. As with the teachers, only the student's last layer is trained.

\encircle{4} \textbf{Student Model Deployment:} Finally, the student model is made publicly available. Users can query the student model with new data from the private distribution. During these queries, the student model uses its \textbf{current statistics} to ensure accurate predictions.

The privacy guarantees in \ours follow directly from the ones in standard PATE~\citep{papernot2018scalable}, as we detail in \Cref{app:pate_privacy_analysis}. The use of programmatically generated data does not incur any additional privacy costs as this data is generated independently of any private data. In a similar vein, the teachers' current statistics are only computed based on the synthetically generated or the query data, which does not alter the aggregation rule and there is no overlap between teachers' private data. Finally, the student model only sees synthetic data paired with noisy aggregated labels that were obtained with privacy guarantees.

\section{Distributed Learning with Our \oursC} 
While the standard PATE framework assumes a centralized party that collects all the data, real-world scenarios often prohibit direct data sharing due to regulations, such as the GDPR (General Data Protection Regulation)~\cite{GDPR2016a}. To address this limitation, we propose \oursC, which combines \ours with the CaPC framework. We present the \oursC protocol and highlight how it overcomes the two major limitations of CaPC, making it truly \textit{practical}.

\subsection{CaPC and its Limitations}
In CaPC, each teacher corresponds to a different collaborating party, for example, different hospitals. Each hospital trains their own teacher model $i$ on locally obtained data. During collaboration, a given party $i$ can query the other collaborators acting as teacher ensemble to obtain labels for additional private data, allowing party $i$ to improve their local model. Unlike PATE, CaPC has no explicit student model, but every teacher acts as a student model when it is their turn to query the ensemble.

To provide privacy for sensitive distributed applications, CaPC introduces additional protection measures that cause significant limitations:
(1) CaPC uses the different parties' private data for querying the other parties. To prevent the other parties from accessing the private data, the data has to be encrypted. As a result, the other parties need to perform \textit{resource-intensive private inference} on this encrypted data.
(2) In CaPC, since the queries are private, they cannot be shared. So each collaborating party can only use them to improve their own local model. However, each party's queries consume from the joint privacy budget. Hence, CaPC results in \textit{only moderate improvements} to multiple distributed models instead of yielding a very strong shared model.

\subsection{\oursC}

\oursC combines the strengths of both \ours and CaPC through multiple steps: (1) Each collaborating party's teacher model is initialized with the same pretrained model weights obtained from pretraining on the programmatically generated data. (2) The private query data from the different parties is replaced by programmatically generated query data. (3) Since this generated data has no privacy concerns and the teacher ensemble outputs a privatized label, the queries and final labels can be publicly released. This enables the training of a joint and public student model. We describe the threat model of \oursC in \Cref{app:distributedCaPC}.

We distinguish between three types of parties in \oursC: (1) \textit{\textbf{Teacher Parties}} are the collaborators that want to improve their predictions by training a joint student model. The models trained by each party correspond to the teacher models in \ours. (2) The \textit{\textbf{Student Party}} can be one of the collaborators or any external party. The student party is responsible for engaging in the computation of the final label and for training the student model, which corresponds to the student model in \ours. (3) The \textit{\textbf{Privacy Guardian}} is a third semi-trusted party that is responsible for protecting privacy of the outputs from the collaborating teacher parties (by adding Gaussian noise). This privacy guardian is needed as, in contrast to \ours where all teachers and the student model are trained by the same party, in \oursC different parties, which cannot share their private data, collaboratively train the student. We present \oursC's full distributed learning protocol in~\Cref{app:distributedCaPC}, and show the core protocol in \Cref{fig:diet-capc}. In the following, we detail how our method overcomes CaPC's limitations. 

\textbf{Synthetic Data Overcomes the Need for Private Inference.} \oursC solves the main issue in CaPC, costly private inference on encrypted data, by leveraging the programmatically generated data. As this data is non-private, it does not have to be encrypted. To train the student model, we simply generate a new sample, and then \textbf{all teachers} \textbf{perform standard inference directly on this unencrypted sample}. Subsequently, \oursC performs the private aggregation of answers from the collaborating parties. This keeps CaPC's DP notion and trust model of a semi-trusted, non-colluding privacy guardian~\citep{capc2021iclr}.

\textbf{A Single Shared Student Model Yields Higher Performance.}
The privacy budget in \oursC for all the private data is \textit{jointly spent} across the teachers to label the newly generated synthetic data. In contrast, in CaPC, the privacy budget is \textit{divided} among the teachers to answer their individual queries. This division of the privacy budget in CaPC is inefficient as it serves to marginally improve many local models instead of significantly improving a single model. In contrast, in \oursC, the whole ensemble of teachers consumes the full budget of $\varepsilon$ and transfers the resulting knowledge to the student model, hence benefiting from the main advantage of the full ensemble to obtain a higher performance than any single teacher. Thus our \oursC provides more benefits to the whole collaboration and becomes especially appealing in collaborative domains, where no party can share raw data but all benefit from a shared model.

\section{Empirical Evaluation}\label{sec:empirical_evaluation}

\textbf{Experimental Setup.}
Our main experiments use the ResNet18 architecture~\citep{he2016residual} for all teachers and the student. But we perform additional experiments using ResNet10 and TinyViT~\citep{tinyvit_2022}. The synthetic datasets considered in the experiments are Dead leaves mixed~\citep{paper_data_baradad2022learninglookingnoise}, StyleGAN-Oriented~\citep{paper_data_baradad2022learninglookingnoise}, FractalDB~\citep{paper_data_kataoka2021pretrainingnaturalimages} and Shaders 21k MixUp~\citep{baradad2022procedural}. We focus on MNIST~\citep{lecun1998mnist}, CIFAR10~\citep{krizhevsky2009learning}, and TissueMNIST (a collection of standardized biomedical images from Kidney Cortex Microscope with 236,386 samples)~\citep{yang2023medmnist} as private datasets. We provide additional details on the setting in \Cref{app:setup}.

\subsection{\ours Significantly Improves Performance}
\begin{figure}[t]
    \centering
    \includegraphics[width=\columnwidth]{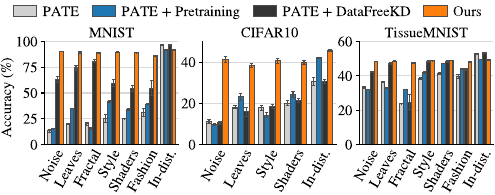}
    \caption{\ours outperforms or matches the performance of PATE without using public data. This figure shows the knowledge transfer capabilities of the different datasets with a privacy budget of $\varepsilon = 6$, $\delta = 10^{-5}$ for MNIST and $\varepsilon = 10$, $\delta = 10^{-5}$ for CIFAR10 and TissueMNIST.}
    \label{fig:schematic_overview}
\end{figure}

\ours consistently outperforms or matches the performance of standard PATE without requiring public data. Our results, presented in \Cref{fig:schematic_overview}, show the accuracy of the student model when using programmatically generated or OOD data for knowledge transfer. On MNIST with $\varepsilon = 6$, \ours beats standard PATE, with $90.18\%$ compared to $13.18\%$ (Noise). Successful knowledge transfer is now possible even when using only random noise, completely removing the necessity of public data. Only in the setting with a sufficient amount of private data for training the teachers from scratch and sufficient same-distribution public data for the knowledge transfer, can standard PATE outperform \ours (\eg light grey bar, rightmost data point for MNIST in \Cref{fig:schematic_overview}). This is because PATE’s teachers are trained directly on the in-distribution data, allowing them to learn task-specific features. In contrast, \ours’s teachers are pretrained on synthetic data, so they learn these features less precisely—a gap that last-layer fine-tuning cannot fully close. However, in general, looking at all other datasets, we see that \ours achieves a consistently high performance and reliably outperforms standard PATE in the absence of public data. In the centralized setting, where all private data can be pooled, DP-SGD can outperform \ours (\Cref{tab:dpsgd}, \Cref{tab:dpsgd_optims}). The purpose of \ours is to remove PATE's need for public in-distribution data and to enable label-only distributed learning, where DP-SGD does not apply.

\begin{figure}[t]
    \centering
    \includegraphics[width=\columnwidth]{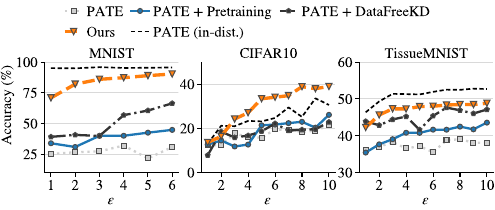}
    \caption{\ours exhibits much better privacy-utility trade-off than PATE when using only the programmatically generated data. Transfer data: StyleGAN for MNIST and TissueMNIST, Shaders21k for CIFAR10; PATE (in-dist.) transfers with public in-distribution data.}
    \label{fig:privacy-utility}
\end{figure}

Additionally, we present the performance of our method for different $\varepsilon$ values in \Cref{fig:privacy-utility}. \ours exhibits a consistent trade-off between privacy budget spent and accuracy gained. While PATE achieves a better trade-off when public data is available (black dashed line), it completely fails in the absence of it (light grey line). In the case of CIFAR10, \ours even outperforms PATE on in-distribution public data. We observe that over all privacy regimes, \ours achieves a significantly better privacy-utility trade-off than PATE when no in-distribution data is available, by leveraging the programmatically generated data and current statistics.

\begin{table*}[t!]
\centering
\small
\begin{tabular}{lccccccc}
\toprule
& \multicolumn{3}{c}{\textbf{Histopathologic Cancer}} & \multicolumn{3}{c}{\textbf{CheXpert}} \\
\cmidrule(lr){2-4} \cmidrule(lr){5-7}
\textbf{Method} & \textbf{Gaussian Noise} & \textbf{Shaders21k} & \textbf{Public data} & \textbf{Gaussian Noise} & \textbf{Shaders21k} & \textbf{Public data} \\
\midrule
\ours & $81.68 \pm 0.39$ & $81.37 \pm 0.53$ & $82.54 \pm 0.18$ & $68.59 \pm 2.46$ & $68.71 \pm 0.87$ & $70.84 \pm 0.69$ \\
PATE & $49.48 \pm 5.04$ & $64.97 \pm 1.26$ & $76.40 \pm 1.10$ & $44.33 \pm 2.95$ & $50.55 \pm 3.30$ & $48.99 \pm 3.61$ \\
\bottomrule
\end{tabular}
\caption{\text{\ours generalizes to larger datasets and model architectures.} The public data column uses in-distribution samples from the private distribution as transfer data. We report the student validation accuracy for $\varepsilon=10, \delta=5\times 10^{-6}$.}
\label{tab:generalization_diet}
\end{table*}

\subsection{Evaluating \ours on Complex Setups}

We also evaluate \ours on more challenging setups with a larger model and more complex private training data. Therefore, we instantiate both teachers and student with a vision transformer, TinyViT~\citep{tinyvit_2022} (20.6 million parameters). We evaluate \ours on (1) a histopathologic cancer dataset~\citep{histopathologic-cancer-detection}, which consists of 220k images of size 96$\times$96$\times$3 %
and (2) the CheXpert dataset~\citep{chexpertdataset}, which consists of 224,316 images of size 320$\times$320$\times$3. For both datasets we use 80\% of the data for teacher training. For CheXpert we perform a 3-class (negative, positive, unclear) classification for the \textit{Lung Opacity} label, since \ours is not designed for multi-label classification. For both datasets we train 50 teachers for PATE and 50 teachers for \ours, where the latter were pretrained using Shaders21k. The full hyperparameter setup is provided in \Cref{app:hyperparameters}. Our results, obtained over three random seeds, in \Cref{tab:generalization_diet} show that our \ours is effective on larger models and complex medical datasets (AUROC in \Cref{tab:medical_metrics}). We observe that \ours consistently outperforms standard PATE by up to 32.2 pp (Gaussian noise, histopathologic cancer), highlighting our approach's ability to scale both in terms of data and model complexity.

\subsection{Ablations of \ours}
\label{sub:ablations}

\textbf{Joint Initialization of Teachers and Students Boosts Performance.} 
The first crucial part of \ours is using the same initialization for all teachers and the student and fine-tuning only the last layer. \Cref{tab:initialization} depicts the accuracies of a ResNet10 student model when trained for MNIST with Gaussian noise with ($\varepsilon=10$, $\delta=10^{-5}$)-DP on labels returned by teachers with same or different initializations and the use of the current statistics. Our results highlight that with the same teacher and student initialization, \ours's performance improves. This is attributed to two reasons.
\begin{table}[ht]
  \centering
  \begin{tabular}{ccc}
    \toprule
    & \textbf{T}:Same  & \textbf{T}:Different \\
    \midrule
    \textbf{S}:Same& \textbf{63.6\%}                 & 51.5\%                           \\ 
    \textbf{S}:Different& 59.2\%                 & 51.4\%                           \\ 
    \bottomrule
  \end{tabular}
  
 \caption{Accuracy for 
  same and different teacher~(T) and student (S) model initializations. We use PATE + DataFreeKD on ResNet10, for MNIST and transfer with Gaussian noise.}
  \label{tab:initialization}
\end{table}

(1) The same initialization across teachers increases their consensus (\Cref{fig:consensus_compare_app}), which lowers the per-query privacy cost, yields more answered queries, and raises the student accuracy (T:Same vs.\ T:Different: 63.6\% vs.\ 51.5\%). (2) The same initialization between teachers and students facilitates the knowledge transfer in the absence of public data. We improve on the same random initialization by pretraining using the synthetic data. We provide guidance on how to select the pretraining dataset in \Cref{tab:fid_guidance}.%

\textbf{Fine-tuning only the Last Layer is Crucial.} 
We vary the fraction of fine-tuned parameters of a ResNet18, starting from the last layer. For both the \textbf{student} (\Cref{fig:ablation_finetuning}) and the \textbf{teachers} (\Cref{tab:ablation_finetuning_teachers}), fine-tuning only the last layer, 0.5\% of the parameters, yields the highest student accuracy. We attribute this to the alignment in the teachers, as they differ only in the last linear layer, which results in more consistent behavior when queried with synthetic data.

\textbf{Using Current Statistics During Inference is Crucial.}
The second  crucial part of \ours is the use of the current statistics during inference. When using the pretrained models with the \os, the gain over PATE is only marginal, as shown by the blue bar in \Cref{fig:schematic_overview}. Only the use of the \textbf{current statistics} allows for successful knowledge transfer due to the mitigation of the covariate shift in the teachers as seen by the dark grey and orange bars. Using the current statistics also further aligns the teachers when queried on the same batch of transfer data, as all share the same mean and standard deviation over that batch. Keeping the BatchNorm buffers frozen at the statistics of the synthetic pretraining data does not help (\Cref{tab:frozen_bn}). These results confirm that \ours's performance relies on the synergy between joint initialization and the use of the current statistics. We provide a theoretical intuition in \Cref{app:theoretical_intuition}.

\subsection{Improved Efficiency, Privacy, and Utility in Distributed Learning with \oursC}
\label{sec:capc_eval}

\textbf{Efficient Inference.} Standard inference on unencrypted data in \oursC is orders of magnitude faster than private inference on encrypted data in CaPC, reducing a forward pass from seconds to milliseconds (\Cref{tab:confidentiality-overhead}). This holds for CaPC's small CryptoNet-ReLU model and for much larger models such as ResNet10 and ResNet18, which run as a standard forward pass on GPU. \oursC thus opens PATE-based collaborative learning to larger models and more complex problems.

\begin{table}[ht]
    \centering
    \small
    \begin{tabular}{@{}l@{\quad}c@{\quad}c@{\quad}c@{}}
    \toprule
    \textbf{Setup} & \textbf{MNIST} & \textbf{CIFAR10} & \textbf{TissueMNIST} \\
    \midrule
    DP-FL &  85.7 $\pm$ 0.22 & 18.5 $\pm$ 0.22 & 48.25 $\pm$ 0.12\\
    \midrule
    CaPC: Greedy  & \textit{$94.79\pm0.01$} & \textit{$40.11\pm0.01$} & \textit{$53.9\pm0.01$} \\
    \quad + pretraining & \textit{$96.99\pm0.59$} & \textit{$63.63\pm1.13$} & \textit{$54.86\pm0.53$} \\
    CaPC: Fair   &  $85.59\pm0.04$ & $39.54\pm0.01$ & $35.48\pm0.03$\\
    \quad + pretraining & $93.64\pm0.40$ & $62.36\pm1.63$ & $36.05\pm3.98$ \\
    \midrule
    \oursC  &  $89.83\pm0.01$ & $41.90\pm0.01$& $48.99\pm0.01$\\
    \bottomrule
    \end{tabular}
    
    \caption{{Performance of \oursC against CaPC and DP-FL.} We set $\varepsilon = 6$, $\delta = 10^{-5}$ for MNIST and $\varepsilon = 10$, $\delta = 10^{-5}$ for both CIFAR10 and TissueMNIST. For \oursC , we pretrain MNIST and TissueMNIST teachers on StyleGAN, and the CIFAR10 teachers on Shaders21k. The models in CaPC are trained from scratch, following~\citep{capc2021iclr}; + pretraining (ours, not part of CaPC) starts from our synthetic-pretrained backbone and fine-tunes all layers. We report test accuracy in CaPC over the improved teachers and in \oursC for the new student~(\%) over 10 seeds.} 
    \label{tab:capc_utility_comparison}
    
\end{table}

\textbf{Improved Privacy-Utility Trade-Offs.} We also compare our \oursC to CaPC in terms of privacy-utility trade-offs for both the \textbf{Greedy Teacher} setup, where a single teacher consumes the entire privacy budget to improve their local model, and the \textbf{Fair Teachers} setup, where the privacy budget is equally split between all teachers.
Our full experimental setup is specified in \Cref{app:capc}.

\textbf{CaPC: Greedy Teacher.} We assume that one teacher uses the entire privacy budget. This yields the maximum accuracy that can  be achieved by a single party in CaPC. While this scenario \textit{can} occur in practice, it is very \textit{unrealistic}. This is because no other party would benefit from the collaboration and, hence, there would be a lack of incentive to participate in it altogether. The scenario can still serve as a theoretical upper bound on the utility that can be achieved. In our experiments, we give the greedy teacher all additional private query samples and let them query until they exhaust the privacy budget.

\textbf{CaPC: Fair Teachers.} In this more realistic setup, we equally split the private query data over the teachers. Each teacher obtains the same fraction of the privacy budget $\varepsilon$. Since the privacy budget does not linearly compose in $(\varepsilon,\delta)$-DP, we divide the budget inside Rényi-DP~\citep{mironov2017renyi}. Since this is the notion that is used in the CaPC and PATE internal privacy accounting, this does not add any overhead. Each teacher can query until they reach their fraction of privacy budget in Rényi-DP. At this point, they have to stop, even when they still have unanswered queries.

Our results in \Cref{tab:capc_utility_comparison} highlight that our \oursC \textit{significantly} outperforms the fair teachers trained from scratch in all cases. The fact that \oursC does not match the upper bound performance of the greedy teacher for MNIST and TissueMNIST stems from the discrepancy in training data between their respective evaluated models. In the case of CaPC, the \textit{teacher} models (whose performance is reported) have been trained on the party's initial private data and the additional new private query data \textbf{from the same distribution}. In contrast, our \textit{student} model has not seen any data from the private training distribution. Instead, it was trained purely on the programmatically generated data, and performs inference at test time using the current statistics. Overall, the results highlight that in realistic collaborative setups with an equally shared privacy budget, \oursC outperforms CaPC trained from scratch. Our synthetic pretraining is not part of CaPC, but it can also improve its performance (+ pretraining), most on CIFAR10. In contrast to CaPC, \oursC does not use any public data from the same distribution as the private set and performs standard (unencrypted) inference.

\textbf{Comparison to DP-FL.} We additionally compare \oursC to central DP-federated learning (DP-FL)~\citep{brendan2018learning_dpfl}, where clients clip their gradients and a trusted server adds noise to the clipped and aggregated gradients. We compare the performance of our \oursC and DP-FL with the same privacy budget and the same number of collaborating parties. We report the DP-FL hyperparameters in \Cref{tab:dpfl_hyperparams}. Our results in \Cref{tab:capc_utility_comparison} show that \oursC outperforms DP-FL. DP-FL performs poorly on CIFAR10 because, with only 50 parties, the added noise is large relative to the signal.

\section{Conclusions}

We introduced \ours, a novel framework that overcomes the primary limitation of standard PATE, namely its reliance on public data from the same distribution as the private dataset to perform the knowledge transfer. The key to the success of \ours is the synergy between programmatically generated synthetic data and data-free knowledge distillation. We also show that our distributed variant, \oursC, solves the main problems of the CaPC framework: by supporting efficient standard inference on GPUs and the training of a shared student model, \oursC facilitates faster and scalable collaboration. Overall, our approach renders private learning feasible in sensitive distributed domains.

\section*{Limitations}

Our approach assumes models with BatchNorm layers, batched inference, last-layer fine-tuning, a shared architecture across parties, and single-label tasks, and we evaluate it on image classification. Extending it to heterogeneous architectures and other modalities is future work.

\section*{Acknowledgments}

Franziska Boenisch received funding from the European Research Council (ERC) under the European Union's Horizon Europe research and innovation programme (grant agreement No 101220235).

\bibliography{main}

\begin{thebibliography}{43}
\providecommand{\natexlab}[1]{#1}

\bibitem[{Abadi et~al.(2016)Abadi, Chu, Goodfellow, McMahan, Mironov, Talwar, and Zhang}]{abadi2016deep}
Abadi, M.; Chu, A.; Goodfellow, I.; McMahan, H.~B.; Mironov, I.; Talwar, K.; and Zhang, L. 2016.
\newblock Deep learning with differential privacy.
\newblock In \emph{Proceedings of the 2016 ACM SIGSAC conference on computer and communications security}, 308--318.

\bibitem[{Balle and Wang(2018)}]{pmlr-v80-balle18a}
Balle, B.; and Wang, Y.-X. 2018.
\newblock Improving the {G}aussian Mechanism for Differential Privacy: Analytical Calibration and Optimal Denoising.
\newblock In Dy, J.; and Krause, A., eds., \emph{Proceedings of the 35th International Conference on Machine Learning}, volume~80 of \emph{Proceedings of Machine Learning Research}, 394--403. PMLR.

\bibitem[{Baradad et~al.(2022)Baradad, Chen, Wulff, Wang, Feris, Torralba, and Isola}]{baradad2022procedural}
Baradad, M.; Chen, R.; Wulff, J.; Wang, T.; Feris, R.; Torralba, A.; and Isola, P. 2022.
\newblock Procedural image programs for representation learning.
\newblock \emph{Advances in Neural Information Processing Systems}, 35: 6450--6462.

\bibitem[{Baradad et~al.(2021)Baradad, Wulff, Wang, Isola, and Torralba}]{paper_data_baradad2022learninglookingnoise}
Baradad, M.; Wulff, J.; Wang, T.; Isola, P.; and Torralba, A. 2021.
\newblock Learning to see by looking at noise.
\newblock In \emph{Proceedings of the 35th International Conference on Neural Information Processing Systems}, NIPS '21. Curran Associates Inc.
\newblock ISBN 9781713845393.

\bibitem[{Biggio et~al.(2012)Biggio, Nelson, Laskov et~al.}]{biggio2012poisoning}
Biggio, B.; Nelson, B.; Laskov, P.; et~al. 2012.
\newblock Poisoning attacks against support vector machines.
\newblock In \emph{Proceedings of the 29th International Conference on Machine Learning, ICML 2012}, 1807--1814.

\bibitem[{Boemer et~al.(2020)Boemer, Cammarota, Demmler, Schneider, and Yalame}]{boemer2020mp2ml}
Boemer, F.; Cammarota, R.; Demmler, D.; Schneider, T.; and Yalame, H. 2020.
\newblock MP2ML: A mixed-protocol machine learning framework for private inference.
\newblock In \emph{Proceedings of the 15th international conference on availability, reliability and security}, 1--10.

\bibitem[{Bucila, Caruana, and Niculescu-Mizil(2006)}]{paper_Bucila2006ModelCompression}
Bucila, C.; Caruana, R.; and Niculescu-Mizil, A. 2006.
\newblock Model compression.
\newblock In \emph{Knowledge Discovery and Data Mining}.

\bibitem[{Chen et~al.(2020)Chen, Kornblith, Norouzi, and Hinton}]{chen2020simple}
Chen, T.; Kornblith, S.; Norouzi, M.; and Hinton, G. 2020.
\newblock A simple framework for contrastive learning of visual representations.
\newblock In \emph{International conference on machine learning}, 1597--1607. PMLR.

\bibitem[{Choquette-Choo et~al.(2021)Choquette-Choo, Dullerud, Dziedzic, Zhang, Jha, Papernot, and Wang}]{capc2021iclr}
Choquette-Choo, C.~A.; Dullerud, N.; Dziedzic, A.; Zhang, Y.; Jha, S.; Papernot, N.; and Wang, X. 2021.
\newblock CaPC Learning: Confidential and Private Collaborative Learning.
\newblock In \emph{ICLR (International Conference on Learning Representations)}.

\bibitem[{Cintaqia et~al.(2025)Cintaqia, Arya, Redmiles, Kumar, McDonald, and Qin}]{cintaqia2025stop}
Cintaqia, P.; Arya, A.; Redmiles, E.~M.; Kumar, D.; McDonald, A.; and Qin, L. 2025.
\newblock Stop the Nonconsensual Use of Nude Images in Research.
\newblock In \emph{The Thirty-Ninth Annual Conference on Neural Information Processing Systems Position Paper Track}.

\bibitem[{Cukierski(2018)}]{histopathologic-cancer-detection}
Cukierski, W. 2018.
\newblock Histopathologic Cancer Detection.
\newblock \url{https://kaggle.com/competitions/histopathologic-cancer-detection}.
\newblock Kaggle.

\bibitem[{De et~al.(2022)De, Berrada, Hayes, Smith, and Balle}]{de2022unlockinghighaccuracydifferentiallyprivate}
De, S.; Berrada, L.; Hayes, J.; Smith, S.~L.; and Balle, B. 2022.
\newblock Unlocking High-Accuracy Differentially Private Image Classification through Scale.
\newblock arXiv:2204.13650.

\bibitem[{Dwork et~al.(2006{\natexlab{a}})Dwork, Kenthapadi, McSherry, Mironov, and Naor}]{paper_differential_privacy}
Dwork, C.; Kenthapadi, K.; McSherry, F.; Mironov, I.; and Naor, M. 2006{\natexlab{a}}.
\newblock Our data ourselves: privacy via distributed noise generation.
\newblock In \emph{Advances in Cryptology-EUROCRYPT}.

\bibitem[{Dwork et~al.(2006{\natexlab{b}})Dwork, McSherry, Nissim, and Smith}]{dwork2006calibrating}
Dwork, C.; McSherry, F.; Nissim, K.; and Smith, A. 2006{\natexlab{b}}.
\newblock Calibrating Noise to Sensitivity in Private Data Analysis.
\newblock In \emph{Theory of Cryptography Conference}, 265--284. Springer.

\bibitem[{{European Parliament and Council of the European Union}(2016)}]{GDPR2016a}
{European Parliament and Council of the European Union}. 2016.
\newblock Regulation ({EU}) 2016/679 of the {European} Parliament and of the Council of 27 {April} 2016 on the Protection of Natural Persons with Regard to the Processing of Personal Data and on the Free Movement of Such Data, and Repealing {Directive} 95/46/{EC} ({General} {Data} {Protection} {Regulation}).
\newblock Official Journal of the European Union, L 119, pp. 1--88. \url{https://data.europa.eu/eli/reg/2016/679/oj}.
\newblock Accessed: 2023-04-13.

\bibitem[{Granqvist et~al.(2024)Granqvist, Song, Cahill, van Dalen, Pelikan, Chan, Feng, Krishnaswami, Jina, and Chitnis}]{granqvist2024pfl}
Granqvist, F.; Song, C.; Cahill, {\'A}.; van Dalen, R.; Pelikan, M.; Chan, Y.~S.; Feng, X.; Krishnaswami, N.; Jina, V.; and Chitnis, M. 2024.
\newblock pfl-research: simulation framework for accelerating research in Private Federated Learning.
\newblock \emph{arXiv:2404.06430}.

\bibitem[{He et~al.(2016)He, Zhang, Ren, and Sun}]{he2016residual}
He, K.; Zhang, X.; Ren, S.; and Sun, J. 2016.
\newblock {Deep Residual Learning for Image Recognition}.
\newblock In \emph{Proceedings of 2016 IEEE Conference on Computer Vision and Pattern Recognition}, CVPR '16, 770--778. IEEE.

\bibitem[{Hinton, Vinyals, and Dean(2015)}]{hinton2015distillingknowledgeneuralnetworkKD}
Hinton, G.; Vinyals, O.; and Dean, J. 2015.
\newblock Distilling the Knowledge in a Neural Network.
\newblock arXiv:1503.02531.

\bibitem[{Ioffe and Szegedy(2015)}]{paper_batchnorm_layers}
Ioffe, S.; and Szegedy, C. 2015.
\newblock Batch Normalization: Accelerating Deep Network Training by Reducing Internal Covariate Shift.
\newblock arXiv:1502.03167.

\bibitem[{Irvin et~al.(2019)Irvin, Rajpurkar, Ko, Yu, Ciurea-Ilcus, Chute, Marklund, Haghgoo, Ball, Shpanskaya, Seekins, Mong, Halabi, Sandberg, Jones, Larson, Langlotz, Patel, Lungren, and Ng}]{chexpertdataset}
Irvin, J.; Rajpurkar, P.; Ko, M.; Yu, Y.; Ciurea-Ilcus, S.; Chute, C.; Marklund, H.; Haghgoo, B.; Ball, R.; Shpanskaya, K.; Seekins, J.; Mong, D.~A.; Halabi, S.~S.; Sandberg, J.~K.; Jones, R.; Larson, D.~B.; Langlotz, C.~P.; Patel, B.~N.; Lungren, M.~P.; and Ng, A.~Y. 2019.
\newblock CheXpert: a large chest radiograph dataset with uncertainty labels and expert comparison.
\newblock In \emph{Proceedings of the Thirty-Third AAAI Conference on Artificial Intelligence and Thirty-First Innovative Applications of Artificial Intelligence Conference and Ninth AAAI Symposium on Educational Advances in Artificial Intelligence}, AAAI'19/IAAI'19/EAAI'19. AAAI Press.
\newblock ISBN 978-1-57735-809-1.

\bibitem[{Kataoka et~al.(2021)Kataoka, Okayasu, Matsumoto, Yamagata, Yamada, Inoue, Nakamura, and Satoh}]{paper_data_kataoka2021pretrainingnaturalimages}
Kataoka, H.; Okayasu, K.; Matsumoto, A.; Yamagata, E.; Yamada, R.; Inoue, N.; Nakamura, A.; and Satoh, Y. 2021.
\newblock Pre-training without Natural Images.
\newblock arXiv:2101.08515.

\bibitem[{Kingma and Ba(2015)}]{kingma2015adamOptimizer}
Kingma, D.~P.; and Ba, J. 2015.
\newblock Adam: A Method for Stochastic Optimization.
\newblock In Bengio, Y.; and LeCun, Y., eds., \emph{ICLR (Poster)}.

\bibitem[{Klause et~al.(2022)Klause, Ziller, Rueckert, Hammernik, and Kaissis}]{klause2022differentiallyprivatetrainingresidual}
Klause, H.; Ziller, A.; Rueckert, D.; Hammernik, K.; and Kaissis, G. 2022.
\newblock Differentially private training of residual networks with scale normalisation.
\newblock arXiv:2203.00324.

\bibitem[{Krizhevsky(2009)}]{krizhevsky2009learning}
Krizhevsky, A. 2009.
\newblock Learning multiple layers of features from tiny images.

\bibitem[{LeCun(1998)}]{lecun1998mnist}
LeCun, Y. 1998.
\newblock The MNIST database of handwritten digits.
\newblock \emph{http://yann. lecun. com/exdb/mnist/}.

\bibitem[{McMahan et~al.(2018)McMahan, Ramage, Talwar, and Zhang}]{brendan2018learning_dpfl}
McMahan, H.~B.; Ramage, D.; Talwar, K.; and Zhang, L. 2018.
\newblock Learning Differentially Private Recurrent Language Models.
\newblock In \emph{International Conference on Learning Representations}.

\bibitem[{Mehta et~al.(2023)Mehta, Krichene, Thakurta, Kurakin, and Cutkosky}]{mehta2023differentially}
Mehta, H.; Krichene, W.; Thakurta, A.~G.; Kurakin, A.; and Cutkosky, A. 2023.
\newblock Differentially Private Image Classification from Features.
\newblock \emph{Transactions on Machine Learning Research}.
\newblock Expert Certification.

\bibitem[{Mironov(2017)}]{mironov2017renyi}
Mironov, I. 2017.
\newblock R{\'e}nyi differential privacy.
\newblock In \emph{2017 IEEE 30th computer security foundations symposium (CSF)}, 263--275. IEEE.

\bibitem[{Papernot et~al.(2017)Papernot, Abadi, Erlingsson, Goodfellow, and Talwar}]{paper_pate1}
Papernot, N.; Abadi, M.; Erlingsson, U.; Goodfellow, I.; and Talwar, K. 2017.
\newblock Semi-supervised knowledge transfer for deep learning from private training data.
\newblock In \emph{Proceedings of the 2017 ICLR conference}.

\bibitem[{Papernot et~al.(2018)Papernot, Song, Mironov, Raghunathan, Talwar, and Erlingsson}]{papernot2018scalable}
Papernot, N.; Song, S.; Mironov, I.; Raghunathan, A.; Talwar, K.; and Erlingsson, {\'{U}}. 2018.
\newblock Scalable Private Learning with {PATE}.
\newblock In \emph{6th International Conference on Learning Representations, {ICLR} 2018, Vancouver, BC, Canada, April 30 - May 3, 2018, Conference Track Proceedings}.

\bibitem[{Papernot et~al.(2021)Papernot, Thakurta, Song, Chien, and Erlingsson}]{Papernot_Thakurta_Song_Chien_Erlingsson_2021}
Papernot, N.; Thakurta, A.; Song, S.; Chien, S.; and Erlingsson, U. 2021.
\newblock Tempered Sigmoid Activations for Deep Learning with Differential Privacy.
\newblock \emph{Proceedings of the AAAI Conference on Artificial Intelligence}, 35(10): 9312--9321.

\bibitem[{Raikwar and Mishra(2022)}]{paper_noise_free_KD}
Raikwar, P.; and Mishra, D. 2022.
\newblock Discovering and Overcoming Limitations of Noise-engineered Data-free Knowledge Distillation.
\newblock In Koyejo, S.; Mohamed, S.; Agarwal, A.; Belgrave, D.; Cho, K.; and Oh, A., eds., \emph{Advances in Neural Information Processing Systems}, volume~35, 4902--4912. Curran Associates, Inc.

\bibitem[{Sander et~al.(2024)Sander, Yu, Sanjabi, Durmus, Ma, Chaudhuri, and Guo}]{sander2024differentially}
Sander, T.; Yu, Y.; Sanjabi, M.; Durmus, A.~O.; Ma, Y.; Chaudhuri, K.; and Guo, C. 2024.
\newblock Differentially Private Representation Learning via Image Captioning.
\newblock In \emph{International Conference on Machine Learning}, 43255--43275. PMLR.

\bibitem[{Tang et~al.(2023)Tang, Panda, Sehwag, and Mittal}]{tang2023differentially}
Tang, X.; Panda, A.; Sehwag, V.; and Mittal, P. 2023.
\newblock Differentially Private Image Classification by Learning Priors from Random Processes.
\newblock In \emph{Thirty-seventh Conference on Neural Information Processing Systems}.

\bibitem[{Torkzadehmahani, Kairouz, and Paten(2019)}]{dp-cgan_2019_CVPRW}
Torkzadehmahani, R.; Kairouz, P.; and Paten, B. 2019.
\newblock DP-CGAN: Differentially Private Synthetic Data and Label Generation.
\newblock In \emph{2019 IEEE/CVF Conference on Computer Vision and Pattern Recognition Workshops (CVPRW)}, 98--104.

\bibitem[{Tram\`{e}r, Kamath, and Carlini(2024)}]{tramer2024positionDPICML}
Tram\`{e}r, F.; Kamath, G.; and Carlini, N. 2024.
\newblock Position: Considerations for Differentially Private Learning with Large-Scale Public Pretraining.
\newblock In Salakhutdinov, R.; Kolter, Z.; Heller, K.; Weller, A.; Oliver, N.; Scarlett, J.; and Berkenkamp, F., eds., \emph{Proceedings of the 41st International Conference on Machine Learning}, volume 235 of \emph{Proceedings of Machine Learning Research}, 48453--48467. PMLR.

\bibitem[{Wu et~al.(2022)Wu, Zhang, Peng, Liu, Xiao, Fu, and Yuan}]{tinyvit_2022}
Wu, K.; Zhang, J.; Peng, H.; Liu, M.; Xiao, B.; Fu, J.; and Yuan, L. 2022.
\newblock TinyViT: Fast Pretraining Distillation for Small Vision Transformers.
\newblock In \emph{Computer Vision – ECCV 2022: 17th European Conference, Tel Aviv, Israel, October 23–27, 2022, Proceedings, Part XXI}, 68–85. Berlin, Heidelberg: Springer-Verlag.
\newblock ISBN 978-3-031-19802-1.

\bibitem[{Yang et~al.(2023)Yang, Shi, Wei, Liu, Zhao, Ke, Pfister, and Ni}]{yang2023medmnist}
Yang, J.; Shi, R.; Wei, D.; Liu, Z.; Zhao, L.; Ke, B.; Pfister, H.; and Ni, B. 2023.
\newblock Medmnist v2-a large-scale lightweight benchmark for 2d and 3d biomedical image classification.
\newblock \emph{Scientific Data}, 10(1): 41.

\bibitem[{Yao(1986)}]{yao_mpc_1986}
Yao, A. C.-C. 1986.
\newblock How to generate and exchange secrets.
\newblock In \emph{27th Annual Symposium on Foundations of Computer Science (sfcs 1986)}, 162--167.

\bibitem[{Yoon, Jordon, and van~der Schaar(2019)}]{paper_yoon2018pategan}
Yoon, J.; Jordon, J.; and van~der Schaar, M. 2019.
\newblock {PATE}-{GAN}: Generating Synthetic Data with Differential Privacy Guarantees.
\newblock In \emph{International Conference on Learning Representations}.

\bibitem[{Yu et~al.(2021)Yu, Zhang, Chen, Yin, and Liu}]{pmlr-v139-yu21f}
Yu, D.; Zhang, H.; Chen, W.; Yin, J.; and Liu, T.-Y. 2021.
\newblock Large Scale Private Learning via Low-rank Reparametrization.
\newblock In Meila, M.; and Zhang, T., eds., \emph{Proceedings of the 38th International Conference on Machine Learning}, volume 139 of \emph{Proceedings of Machine Learning Research}, 12208--12218. PMLR.

\bibitem[{Yu et~al.(2024)Yu, Sanjabi, Ma, Chaudhuri, and Guo}]{yu2024vip}
Yu, Y.; Sanjabi, M.; Ma, Y.; Chaudhuri, K.; and Guo, C. 2024.
\newblock {V}i{P}: A Differentially Private Foundation Model for Computer Vision.
\newblock In \emph{Proceedings of the 41st International Conference on Machine Learning}.

\bibitem[{Zhang et~al.(2025)Zhang, Xue, Zheng, Xie, Zhang, Jiang, and Lou}]{zhang2025cipherprune}
Zhang, Y.; Xue, J.; Zheng, M.; Xie, M.; Zhang, M.; Jiang, L.; and Lou, Q. 2025.
\newblock CipherPrune: Efficient and Scalable Private Transformer Inference.
\newblock In \emph{The Thirteenth International Conference on Learning Representations}.

\end{thebibliography}

\appendix
\onecolumn
\section{Experimental Setup}
\label{app:setup}

\subsection{Datasets}
\label{app:KID_scores}
\label{app:data}

\newcommand{\mywidth}{0.9}
\begin{figure*}[h]
    \centering
    \begin{subfigure}[b]{0.48\textwidth}
        \centering
    \includegraphics[width = \mywidth\textwidth]{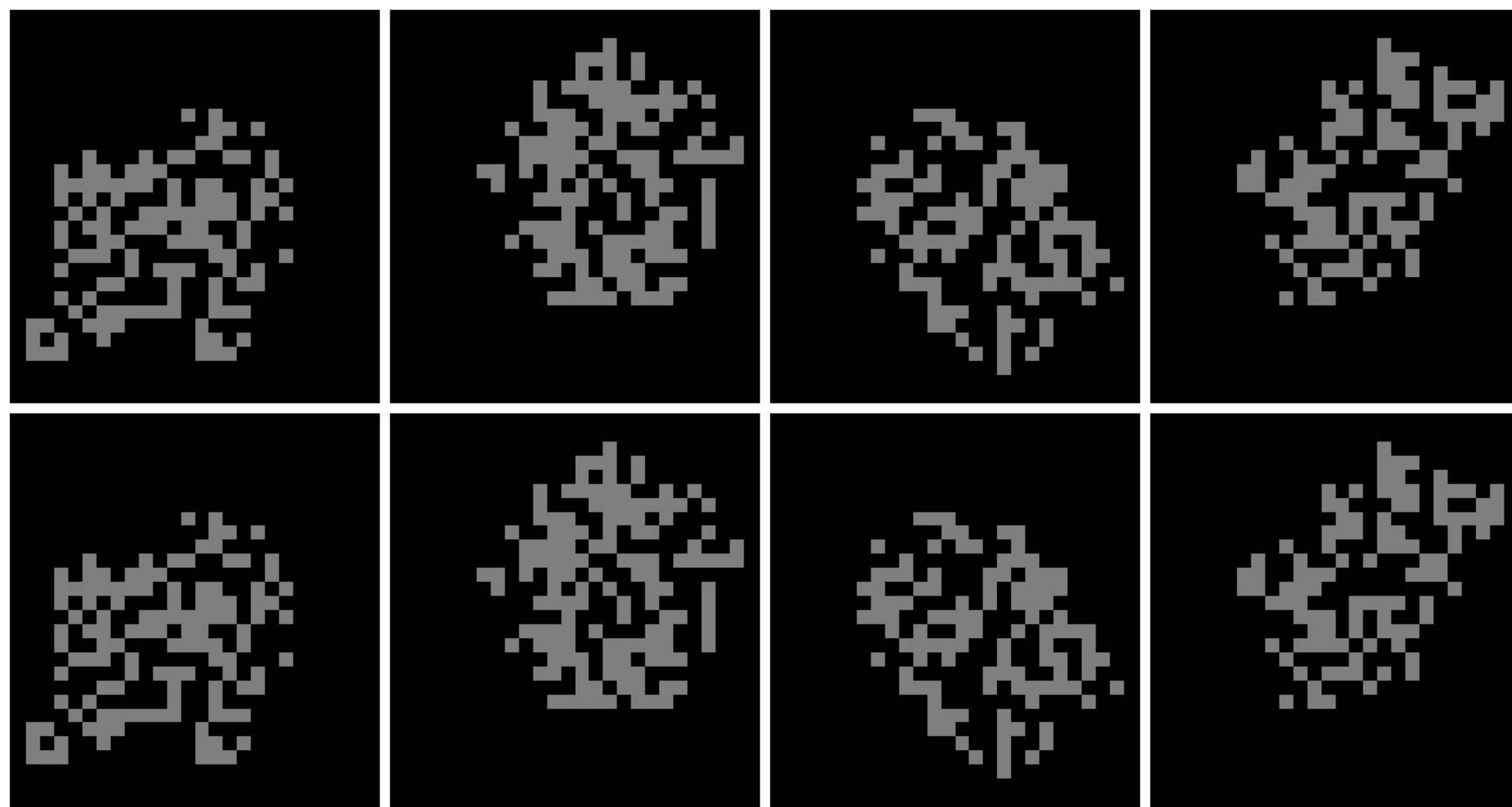}
        \caption{Top row: Original FractalDB images~\citep{paper_data_kataoka2021pretrainingnaturalimages}, Bottom row: Rescaled to be (28px, 28px).}
        \label{fig:fractal}
    \end{subfigure}
    \hfill
    \begin{subfigure}[b]{0.48\textwidth}
        \centering
    \includegraphics[width = \mywidth\textwidth]{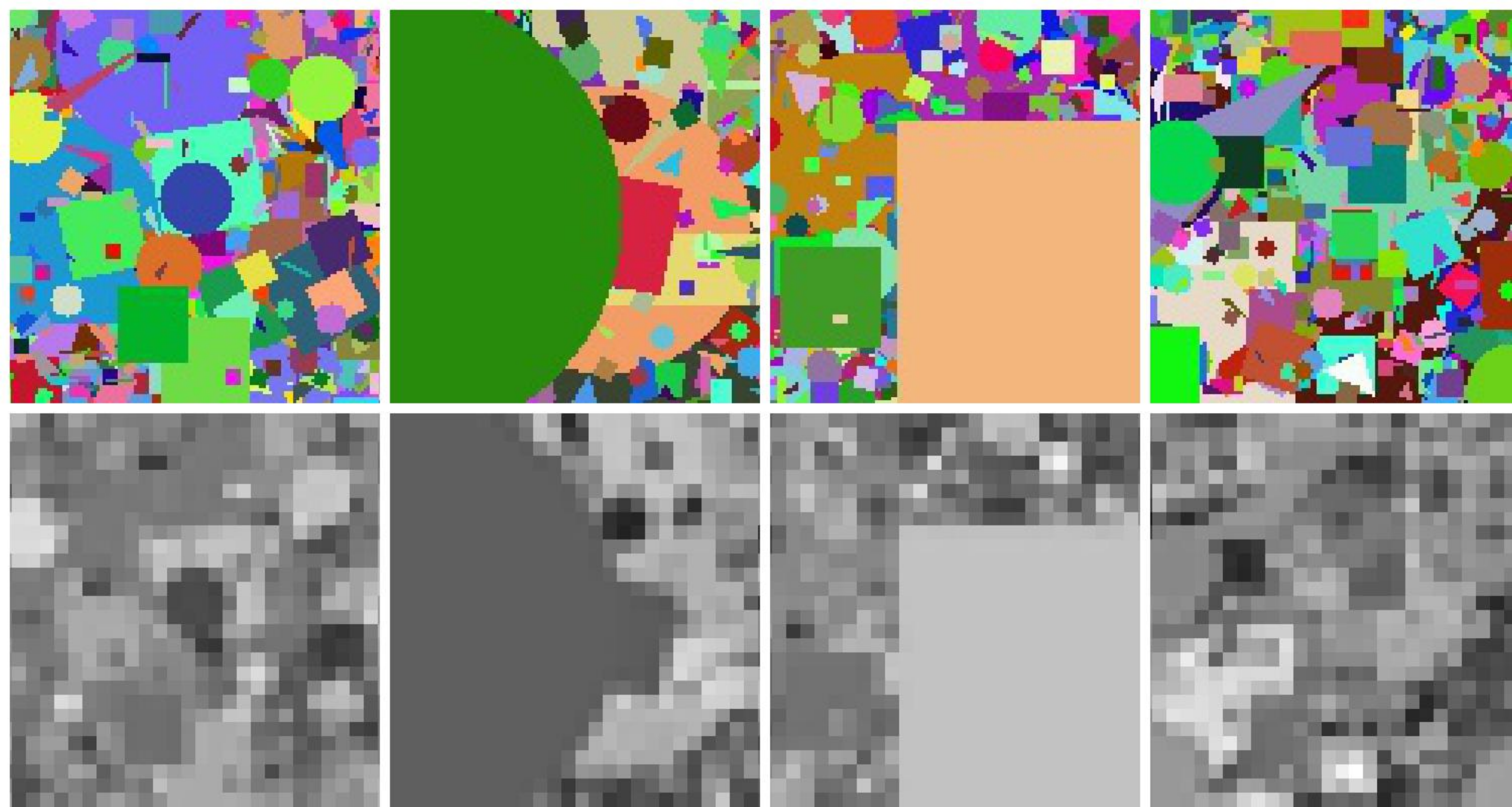}
        \caption{Top row: Original Dead leaves mixed images~\citep{paper_data_baradad2022learninglookingnoise}, Bottom row: Rescaled to be (28px, 28px).}
        \label{fig:dead}
    \end{subfigure}
    
    \begin{subfigure}[b]{0.48\textwidth}
        \centering
    \includegraphics[width = \mywidth\textwidth]{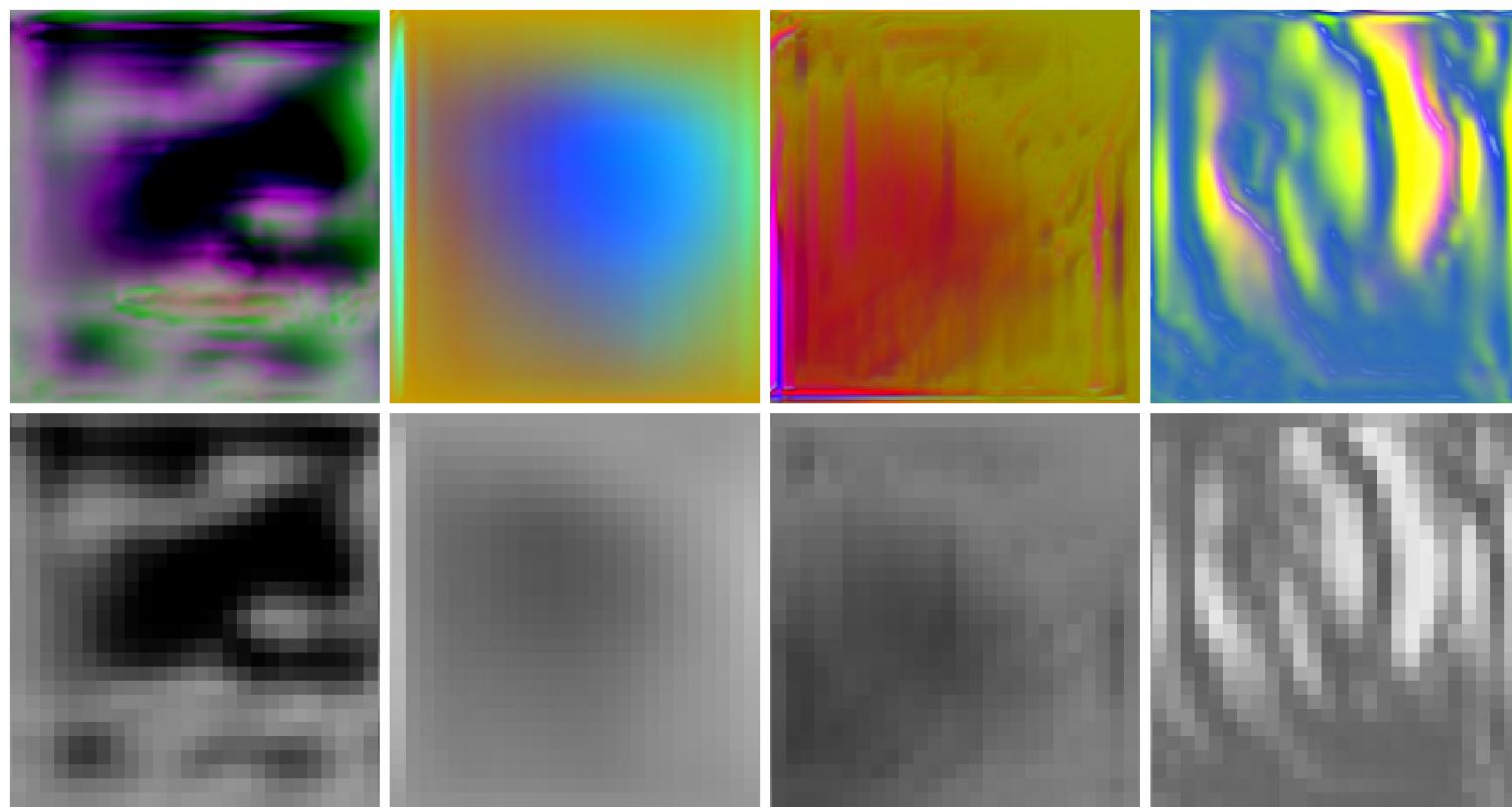}
        \caption{Top row: Original StyleGAN-oriented images~\citep{paper_data_baradad2022learninglookingnoise}, Bottom row: Rescaled to be (28px, 28px).}
        \label{fig:stylegan}
    \end{subfigure}
    \hfill
    \begin{subfigure}[b]{0.48\textwidth}
        \centering
    \includegraphics[width = \mywidth\textwidth]{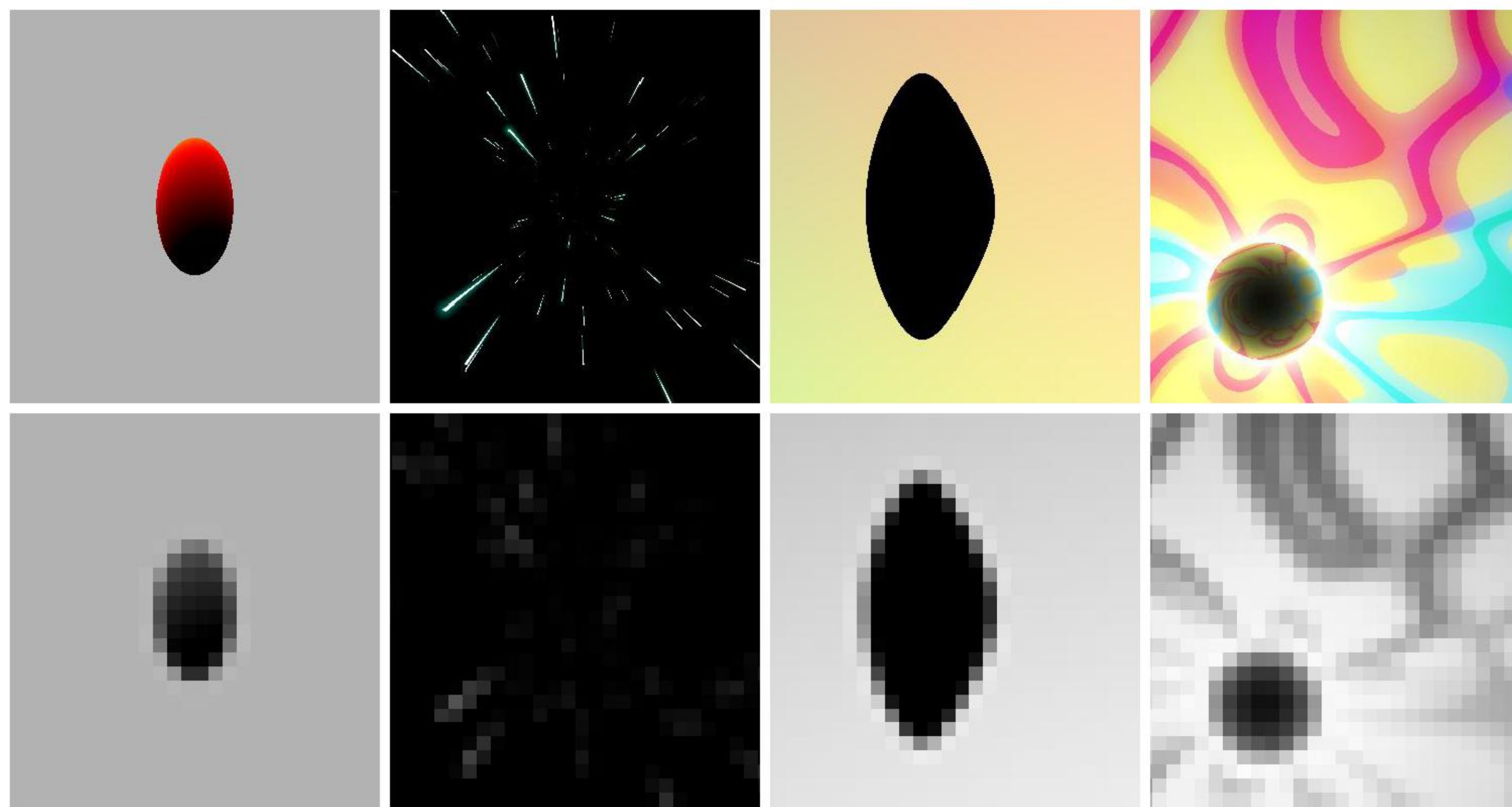}
    \caption{Top row: Original Shaders21k images~\citep{baradad2022procedural}, Bottom row: Rescaled to be (28px, 28px).}
        \label{fig:shaders}
    \end{subfigure}
    \caption{Examples of programmatically generated data.}
    \label{fig:data_full}
\end{figure*}

 For the synthetic datasets, we use the code and data made available by the authors \citet{paper_data_kataoka2021pretrainingnaturalimages, paper_data_baradad2022learninglookingnoise, baradad2022procedural}. We downloaded the datasets Dead-leaves mixed and StyleGAN-oriented from \url{http://data.csail.mit.edu/noiselearning/zipped_data/large_scale/dead_leaves-mixed.zip} and \url{http://data.csail.mit.edu/noiselearning/zipped_data/large_scale/stylegan-oriented.zip}. For Shaders21k we used the code previously available under \url{http://data.csail.mit.edu/synthetic_training/shaders21k/all_codes.zip}. For FractalDB we generated the synthetic data using 1000 categories with a weight of 0.4, fill rate of 0.2 and image size of 28 pixels. We present additional examples of programmatically generated data used as public data in \Cref{fig:data_full}. 

We focus specifically on programmatically generated data, as it introduces no additional privacy leakage, compared to public data~\citep{tramer2024positionDPICML, cintaqia2025stop}, and as public data is often unavailable in privacy-sensitive domains. Programmatically generated data is the only category of data that is guaranteed to carry zero privacy risk by construction, requires no collection or curation, and remains permissible under strict regulatory frameworks.

\begin{table}[h]

\centering
\small
\begin{tabular}{ccc}
\toprule
\textbf{Architecture} & Number of teachers & Average Teacher Validation Accuracy\\
\midrule
\textit{ResNet10} & 200 & 85.91\% \\
\textit{ResNet18} & 200 & 89.34\% \\
\bottomrule
\end{tabular}
\vskip -0.1in
\caption{\text{Teacher accuracy on MNIST.} We report the average teacher performance on MNIST.}
\label{tab:teacher_model}
\end{table}

\subsection{Models}

In line with Standard PATE~\citep{papernot2018scalable}, we also experiment with ResNet10 in \Cref{tab:num_samples_main_results}. Additionally, we include ResNet18. Teacher accuracies for MNIST are presented in \Cref{tab:teacher_model}.

For \ours, the programmatically generated datasets are used to pretrain a ResNet18 model, which serves as the initialization for the teachers and the student. Pretraining is conducted for either 75 epochs on StyleGAN or 15 epochs on Shaders21k using the SimCLR~\citep{chen2020simple} self-supervised learning framework, with a learning rate of $3 \times 10^{-4}$, two views per image, a batch size of 256, and a feature dimension of 128.

The data is resized to match the final task dimensions before training. We select the Shaders21k-pretrained backbone for CIFAR10 and the StyleGAN-pretrained backbone for MNIST and TissueMNIST. Specifically, for CIFAR10, we resize the Shaders21k data to 32×32×3, while for the grayscale MNIST task, we resized the StyleGAN data to 28×28×1. After pretraining, only the last layer is fine-tuned on the sensitive private data for teachers and the transfer data + private label for the student. We further show how the pretraining data can be selected in \Cref{app:pretraining_choice}.

\subsection{Hyperparameters}
\label{app:hyperparameters}
We detail all hyperparameters of our experiments in \Cref{tab:hyperparameters}. Through extensive analysis of the privacy budget, we derived different privacy parameters for each dataset, depending on the number of teachers and the consensus of the transfer dataset. The number of samples per synthetic dataset are detailed in \Cref{tab:hyper_pretraining}. For the synthetic pretraining we use the standard data-views from SimCLR, namely \textbf{RandomResizedCrop} to the final size, \ie 28$\times$28 for the pretraining for MNIST and TissueMNIST as well as 32$\times$32 for the pretraining of CIFAR10. Then a \textbf{RandomHorizontalFlip}, a \textbf{RandomColorJitter} with a probability of 0.8, a \textbf{GaussianBlur} with a kernel size of $0.1\times$ the image size are applied. For CIFAR10 pretraining we also apply a \textbf{RandomGrayscale} with probability of 0.2. Our experiments are performed on Ubuntu 22.04, with Intel(R) Xeon(R) Gold 6330 CPU and NVIDIA A40 Graphics Card with 40 GB of memory. To run our experiments we used CUDA Version 12.5 and Python 3.12.4.

\begin{table}[H]
\footnotesize
    
    \begin{subtable}[h]{0.4\textwidth}
        \centering
        \begin{tabular}{ccccc}
        \toprule
        & Num Teachers & $T$ & $\sigma_1$ & $\sigma_2$ \\
        \midrule
        MNIST & 200 & 150 & 120 & 40\\
        CIFAR10 & 50 & 50 & 30 & 15\\
        TissueMNIST & 250 & 170 & 100 & 40\\
        Histopathologic Cancer & 50 & 50 & 30 & 15\\
        CheXpert & 50 & 50 & 30 & 15\\
        \bottomrule
       \end{tabular}
       \caption{Confident-GNMax parameters.}
       \label{tab:hyper_pate}
    \end{subtable}
    \hfill
    \begin{subtable}[h]{0.7\textwidth}
        \centering
    \begin{tabular}{cc}
        \toprule
        & Num Gen Samples\\
        \midrule
        Shaders21k & 1300000\\
        StyleGAN & 105000\\
        Dead Leaves & 105000\\
        \bottomrule
       \end{tabular}
        \caption{Number of synthetic samples.}
        \label{tab:hyper_pretraining}
     \end{subtable}
     \quad
     \begin{subtable}[h]{1.0\textwidth}
        \centering
    \begin{tabular}{cccccc}
        \toprule
        & Epochs & LR & Optimizer & Batch Size & Pretraining Dataset\\
        \midrule
        MNIST & 50 & $10^{-3}$ & Adam& 256 & StyleGAN-oriented\\
        CIFAR10 & 50 & $10^{-3}$ & Adam & 128 & Shaders21k MixUp\\
        TissueMNIST & 50 & $10^{-3}$ & Adam & 256 & StyleGAN-oriented\\
        Histopathologic Cancer & 50 & $10^{-3}$ & Adam & 128 & Shaders21k MixUp\\
        CheXpert & 50 & $10^{-3}$ & Adam & 128 & Shaders21k MixUp\\
        \bottomrule
       \end{tabular}
        \caption{Training Hyperparameters.}
        \label{tab:hyper_training}
     \end{subtable}
     
     \caption{Hyperparameters used in our experiments. We use the standard Adam optimizer~\citep{kingma2015adamOptimizer}.
     }
     \label{tab:hyperparameters}
\end{table}
\begin{table}[h]

    \centering
    \begin{tabular}{cccc}
    \toprule
    Dataset & Number of teachers & Pretraining dataset & Avg. Teacher Accuracy \\
    \midrule
    MNIST  & 200 &  Dead Leaves Mixed & 84.46\%\\
    MNIST  & 200 &  StyleGAN-oriented& 85.13\%\\
    MNIST  & 200 &  Shaders21k MixUp & 76.14\%\\
    \midrule
    CIFAR10& 50 & Shaders21k & 46.72\%\\
    \midrule
    TissueMNIST  & 250 &  Dead Leaves Mixed & 46.5\%\\
    TissueMNIST  & 250 &  StyleGAN-oriented & 48.8\%\\
    TissueMNIST  & 250 &  Shaders21k MixUp & 43.57\%\\
    \bottomrule
    \end{tabular}
    \caption{Accuracies of teachers on different pretraining backbones. We evaluate the teacher models on the test data of the target data set, after they were fine-tuned on their share of private data.}
    \label{tab:pretraining_accuracies}
\end{table}

\renewcommand{\mycolspace}{1pt}
\addtolength{\tabcolsep}{\mycolspace} 
\begin{table}[ht]
\centering

\begin{subtable}[H]{\linewidth}
\centering
    \begin{tabular}{ccccc}
    \toprule
    Transfer-Dataset & $\varepsilon = $5 & $\varepsilon = $8 & $\varepsilon = $10 & $\varepsilon = $20 \\ \midrule
    MNIST + OS & 2882 & 4631* & - & - \\ 
    MNIST + CS & 2927 & 4717* & - & - \\ 
    Noise + OS & 2059 & 4514 & 6578 & 19713 \\
    Noise + CS & 1222 & 2732 & 3942 & 11967 \\ 
    FractalDB + OS & 2381 & 5291 & 7682 & 23036 \\ 
    FractalDB + CS & 1548 & 3465 & 5023 & 15033 \\ 
    Shaders21k + OS & 1986 & 4454 & 6350 & 19351 \\ 
    Shaders21k + CS & 1983 & 4400 & 6393 & 19232 \\ 
    Leaves + OS & 1389 & 3191 & 4663 & 13907 \\
    Leaves + CS & 1674 & 3700 & 5416 & 16316 \\ 
    StyleGAN + OS & 1839 & 4054 & 5889 & 17843 \\ 
    StyleGAN + CS & 2017 & 4468 & 6521 & 19673 \\ 
    FMNIST + OS & 724 & 1569 & 2316 & 6989 \\ 
    FMNIST + CS & 849 & 1885 & 2745 & 8268 \\ 
    \bottomrule
    \end{tabular}
    \caption{Number of labels returned.}
    \label{tab:num_samples_main_results}
    \end{subtable}

    \begin{subtable}[h]{\linewidth}
    \centering
    \begin{tabular}{ccccc}
    \toprule
    Transfer-Dataset & $\varepsilon = $5 & $\varepsilon = $8 & $\varepsilon = $10 & $\varepsilon = $20 \\ \midrule
    MNIST + OS & 95.2\% $\pm$ 0.3\% & 95.8*\% $\pm$ 0.8\% & - & - \\ 
    MNIST + CS & 95.9\% $\pm$ 0.4\% & 96.6*\% $\pm$ 0.5\% & - & - \\ 
    Noise + OS & 9.6\% $\pm$ 0.4\% & 9.3\% $\pm$ 0.1\% & 9.4\% $\pm$ 0.1\% & 9.7\% $\pm$ 0.4\% \\ 
    Noise + CS & 34.8\% $\pm$ 2.7\% & 52.6\% $\pm$ 2.1\% & 61.8\% $\pm$ 1.0\% & 76.7\% $\pm$ 1.8\% \\ 
    FractalDB + OS & 10.9\% $\pm$ 0.8\% & 13.1\% $\pm$ 1.2\% & 12.7\% $\pm$ 1.6\% & 18.2\% $\pm$ 1.0\% \\ 
    FractalDB + CS & 58.5\% $\pm$ 1.7\% & 72.2\% $\pm$ 1.4\% & 75.9\% $\pm$ 1.2\% & 85.3\% $\pm$ 0.9\% \\ 
    Shaders21k + OS & 25.7\% $\pm$ 1.6\% & 27.4\% $\pm$ 1.3\% & 30.3\% $\pm$ 1.1\% & 33.0\% $\pm$ 0.9\% \\ 
    Shaders21k + CS & 45.9\% $\pm$ 3.0\% & 55.1\% $\pm$ 1.9\% & 57.1\% $\pm$ 2.4\% & 65.1\% $\pm$ 2.1\% \\ 
    Leaves + OS & 34.1\% $\pm$ 2.3\% & 37.9\% $\pm$ 4.4\% & 40.1\% $\pm$ 3.7\% & 44.4\% $\pm$ 1.2\% \\ 
    Leaves + CS & 58.7\% $\pm$ 0.8\% & 68.1\% $\pm$ 2.8\% & 72.7\% $\pm$ 2.1\% & 82.7\% $\pm$ 0.9\% \\ 
    StyleGAN + OS & 36.2\% $\pm$ 1.3\% & 36.9\% $\pm$ 1.5\% & 40.1\% $\pm$ 1.3\% & 44.6\% $\pm$ 2.8\% \\ 
    StyleGAN + CS & 50.1\% $\pm$ 2.6\% & 58.3\% $\pm$ 2.4\% & 62.5\% $\pm$ 2.8\% & 71.1\% $\pm$ 1.8\% \\ 
    FMNIST + OS & 40.0\% $\pm$ 0.7\% & 43.5\% $\pm$ 1.0\% & 45.9\% $\pm$ 1.6\% & 50.9\% $\pm$ 1.1\% \\ 
    FMNIST + CS & 54.2\% $\pm$ 1.1\% & 59.8\% $\pm$ 2.2\% & 63.7\% $\pm$ 1.3\% & 75.2\% $\pm$ 0.9\% \\ 
    \bottomrule
    \end{tabular}
    \caption{Student accuracy.}
    \end{subtable}
    \caption{The resulting number of labels returned and the student accuracy for the standard knowledge transfer from PATE (no pretraining) and ResNet10 using different transfer datasets for MNIST. We set the following parameters for PATE: $T=150,\ \sigma_1=120,\ \sigma_2=40,\ \delta=10^{-5}$ for all datasets. $T=200,\ \sigma_1=100,\ \sigma_2=20,\ \delta=10^{-5}$ for FMNIST (Fashion MNIST dataset). \emph{*There is not enough public data to fulfill the whole privacy budget, $\varepsilon=6.47$}. Note that OS denotes \os and CS represents current statistics.}
\end{table}
\addtolength{\tabcolsep}{-\mycolspace}

\subsection{DP-FL hyperparameters}
\label{app:dp_fl_section}

We additionally compare \oursC to a differentially private distributed learning setting, namely central DP-federated learning (FL)~\citep{brendan2018learning_dpfl}. In central DP-FL, a joint model is trained by a central server and sent to each collaborating party. Each party then performs local training, and obtains a gradient, clips it, and shares it with the server. The server adds noise to the gradients, before updating the global model. We use the same number of federated parties in central DP-FL, as we have teacher parties in \oursC. The hyperparameters for each setting are reported in \Cref{tab:dpfl_hyperparams}. We implement central DP-FL using the pfl-research library~\citep{granqvist2024pfl} and the Gaussian privacy mechanism~\citep{pmlr-v80-balle18a} for the privacy accounting.

\begin{table}[H]
    \centering
    
    \resizebox{\linewidth}{!}{
    \begin{tabular}{ccccccccccc}
    \toprule
      Dataset & Model architecture & Number of parties & $\varepsilon$ & $\delta$ & central iterations & local epochs & clipping bound & local learning rate & central learning rate & noise scale  \\
     \midrule
      MNIST & ResNet18 & 200 & 6 & 1e-5 & 50 & 2 & 1.0 & 0.01 & 1.0 & 1.0 \\
      CIFAR10 & ResNet9 & 50 & 10 & 1e-5 & 50 & 2 & 1.0 & 0.01 & 0.1 & 1.0 \\
      TissueMNIST & ResNet18 & 250 & 10 & 1e-6 & 50 & 2 & 1.0 & 0.01 & 1.0 & 1.0\\
     \bottomrule
    \end{tabular}
    }
    \caption{Hyperparameters used for the DP-FL evaluation.}
    \label{tab:dpfl_hyperparams}
\end{table}

\subsection{CaPC Utility Evaluation Setup}
\label{app:capc}
\textbf{MNIST.} For the evaluation of MNIST, we assume 200 teachers, each instantiated as a ResNet18 model. The 60k training data points are evenly split into 200 subsets of 300 samples each, serving as individual training data for the teachers. We fine-tune only the last layer of each model using these subsets. Following CaPC, we designate 9k samples from the test set as additional private data, allowing teachers to query each other, obtain labels, and refine their own models. The remaining 1k test samples are used for performance assessment. Since the order of queries in PATE and CaPC influences the number of queries that can be answered within a given privacy budget (\eg queries rejected due to low consensus incur lower costs, allowing more queries overall), we repeat our experiment across 10 different random seeds. These seeds correspond to different random orderings of private samples for the greedy teacher baseline and varying assignments of the 9k samples across the 200 teachers for the fair baseline.
For \oursC, we discard the 9k in-distribution queries and instead use StyleGAN-oriented synthetic data while maintaining the same privacy budget ($\varepsilon=6$ (MNIST), $\varepsilon=10$ (CIFAR10, TissueMNIST)). This additional in-distribution data provides CaPC with a practical advantage over \oursC. \oursC utilizes ResNet18 models pretrained on StyleGAN-oriented. 

\textbf{TissueMNIST.} TissueMNIST is evaluated on 250 teachers, instantiated as a ResNet18 model. The 165k training data points are split evenly among the teachers. We assume $90\%$ (42k samples) of the test set as private data, on which the teachers can query each other. The rest is used to evaluate the performance of the models. For \oursC we use ResNet18 models pretrained on StyleGAN and discard the 42k in-distribution samples. Instead we use StyleGAN-oriented synthetic data with the same privacy budget.

\textbf{CIFAR10.} For the evaluation of CIFAR10, we assume 50 teachers, each instantiated as a ResNet18 model. We split the 50k training data points evenly into 50 subsets of 1k samples each, serving as individual training data for the teachers. 9k samples of the test set are chosen as additional private data and the remaining 1k are left for performance assessment. For \oursC we use ResNet18 models pretrained on Shaders21k and utilize Shaders21k synthetic data for the student training instead of the in-distribution data.

\section{Additional Experiments}
\label{app:experiments}

\subsection{Model Architecture}

\begin{table}[H]

\centering
\begin{tabular}{cccc}
\toprule
 & ResNet18 & VGG9 & DenseNet121 \\
\midrule
\ours & 89.83\% & 74.42\% & 36.19\%\\
PATE & 25.33\% & 13.73\% & 15.10\%\\

\bottomrule
\end{tabular}
\vskip -0.1in
\caption{We compare PATE and \ours in a setting \textit{without} public data using different model architectures. The target dataset is MNIST and the transfer dataset is StyleGAN with a privacy budget of $\varepsilon = 6, \delta = 10^{-5}$.}
\label{tab:models}
\end{table}

We investigate the performance of different model architectures in \Cref{tab:models} and show that while ResNet18 performs best, our results are still transferable to other model architectures like VGG9. This aligns with the findings from the data-free KD paper~\citep{paper_noise_free_KD}. The performance drop comes from a difference in teacher performance after pretraining, yet our \ours still outperforms PATE when there is no public data available. Note that our experiments with ResNet18 strike a good balance between the task and model complexity (VGG9 has a small learning capacity while we do not have enough data for DenseNet121).

\textbf{Assumptions.} \ours and \oursC require (1) BatchNorm layers, to apply the current statistics; (2) batched inference with at least 16 samples (\Cref{fig:ablation_current_statistics}); and (3) single-label classification. A shared pretrained backbone across teachers and student is optional but improves performance (\Cref{tab:initialization}); all our experiments use the same architecture for all parties, and heterogeneous architectures are left for future work. Fine-tuning beyond the last layer is supported but lowers accuracy (\Cref{fig:ablation_finetuning}, \Cref{tab:ablation_finetuning_teachers}).

\subsection{Frozen BatchNorm Buffers}\label{app:frozen_bn}
An alternative to current statistics is to keep the BatchNorm layers in evaluation mode during teacher fine-tuning, so that the buffers retain the statistics of the synthetic pretraining data and match the synthetic queries. We freeze the BatchNorm layers either only in the teachers, or in both teachers and student. \Cref{tab:frozen_bn} shows that both variants fall clearly below \ours. Frozen buffers fit the synthetic data but not the private data, so the last layer is trained and deployed on mismatched features. With current statistics, the private data and the synthetic queries are each normalized with their own batch statistics, so the last layer sees consistent features.

\begin{table}[h]
\centering
\begin{tabular}{llccc}
\toprule
\textbf{Dataset} & \textbf{Transfer data} & \textbf{\ours} & \textbf{Frozen BN (T)} & \textbf{Frozen BN (T+S)} \\
\midrule
MNIST & StyleGAN-oriented & $89.59\pm0.69$ & $55.46\pm0.66$ & $68.00\pm4.11$ \\
MNIST & Gaussian noise & $90.18\pm0.11$ & $19.02\pm1.03$ & $17.26\pm6.15$ \\
CIFAR10 & Shaders21k & $40.56\pm0.81$ & $25.51\pm0.98$ & $28.95\pm0.55$ \\
CIFAR10 & Gaussian noise & $41.31\pm1.38$ & $16.24\pm0.96$ & $11.92\pm1.98$ \\
\bottomrule
\end{tabular}
\caption{\textbf{Current statistics outperform frozen BatchNorm buffers.} Student accuracy (\%, 5 seeds) when freezing the BatchNorm buffers in the teachers (T) or in teachers and student (T+S).}
\label{tab:frozen_bn}
\end{table}

\subsection{Student Ablation}

\begin{figure}[h]
\centering
  \includegraphics[width=0.5\linewidth]{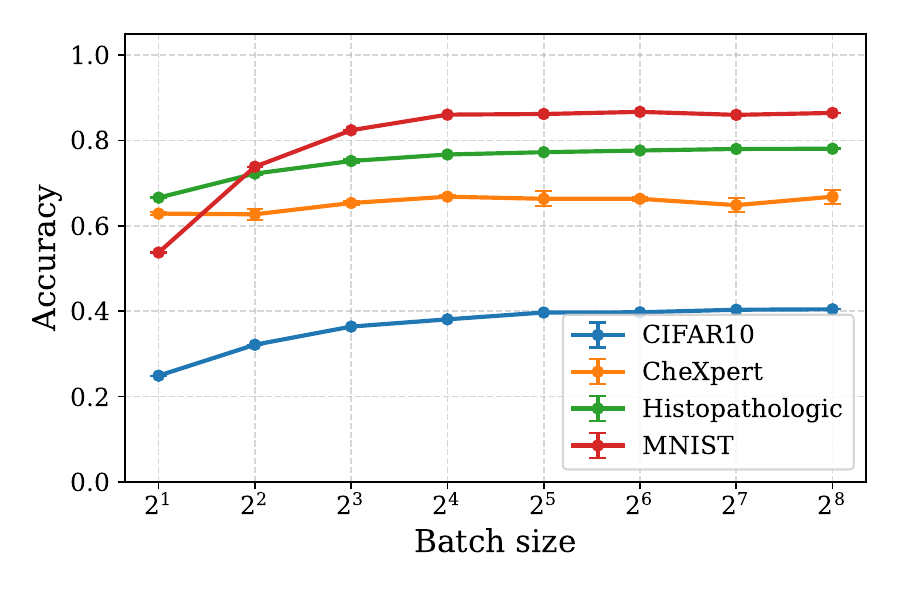}
  \caption{\text{To fully leverage the current statistics we only need a batch size of at least 16.} We report the student validation accuracy on the MNIST, CIFAR10, CheXpert and Histopathologic datasets when the student was trained using Gaussian Noise.}
  \label{fig:ablation_current_statistics}
\end{figure}

\textbf{Only 16 samples are required during inference.} We perform additional experiments on the batch size required to achieve the best possible performance with the student model when leveraging the current statistics. We train the \ours student as a ResNet18 model using Gaussian noise as transfer data for the MNIST and CIFAR10 datasets. In \Cref{fig:ablation_current_statistics} we report the validation accuracy of the student when using the current statistics with different batch sizes. We find that already a batch size of 16 leads to stable and high performance. To increase utility for any single sample, a model provider can fill the mini-batch with other IID data for inference. Since inference on models is extremely fast, especially in comparison to training, this adds only negligible compute overhead. Additionally we perform the same experiment for the TinyViT architecture on the larger CheXpert and Histopathologic datasets and observe the same trend, that small batch sizes during inference lead to stable performance.

\begin{figure}[ht]
\centering
  \begin{subfigure}{0.47\linewidth}
    \includegraphics[width=\linewidth]{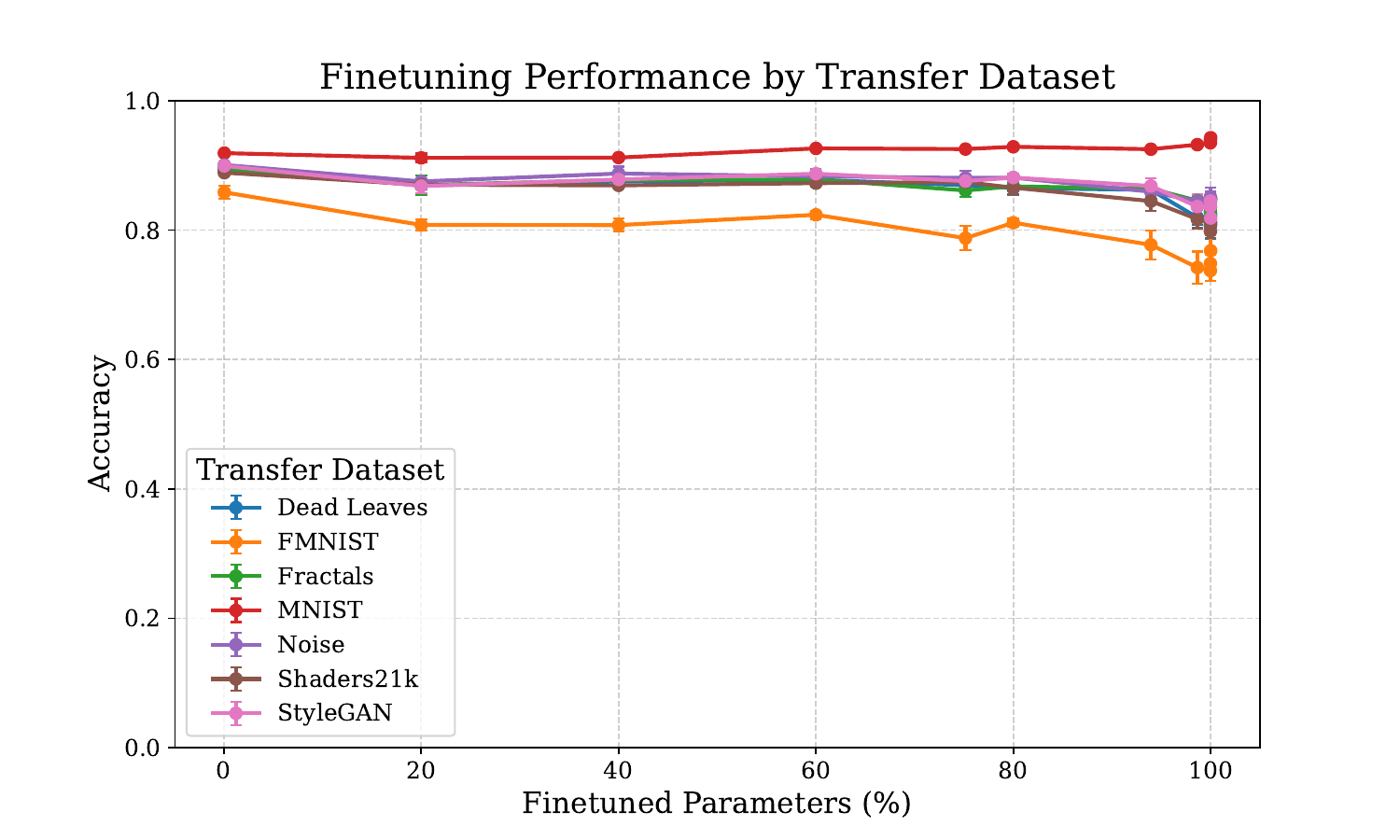}
    \caption{MNIST}
    \label{fig:ablation_finetuning_MNIST}
  \end{subfigure}
  \hfill
  \begin{subfigure}{0.47\linewidth}
    \includegraphics[width=\linewidth]{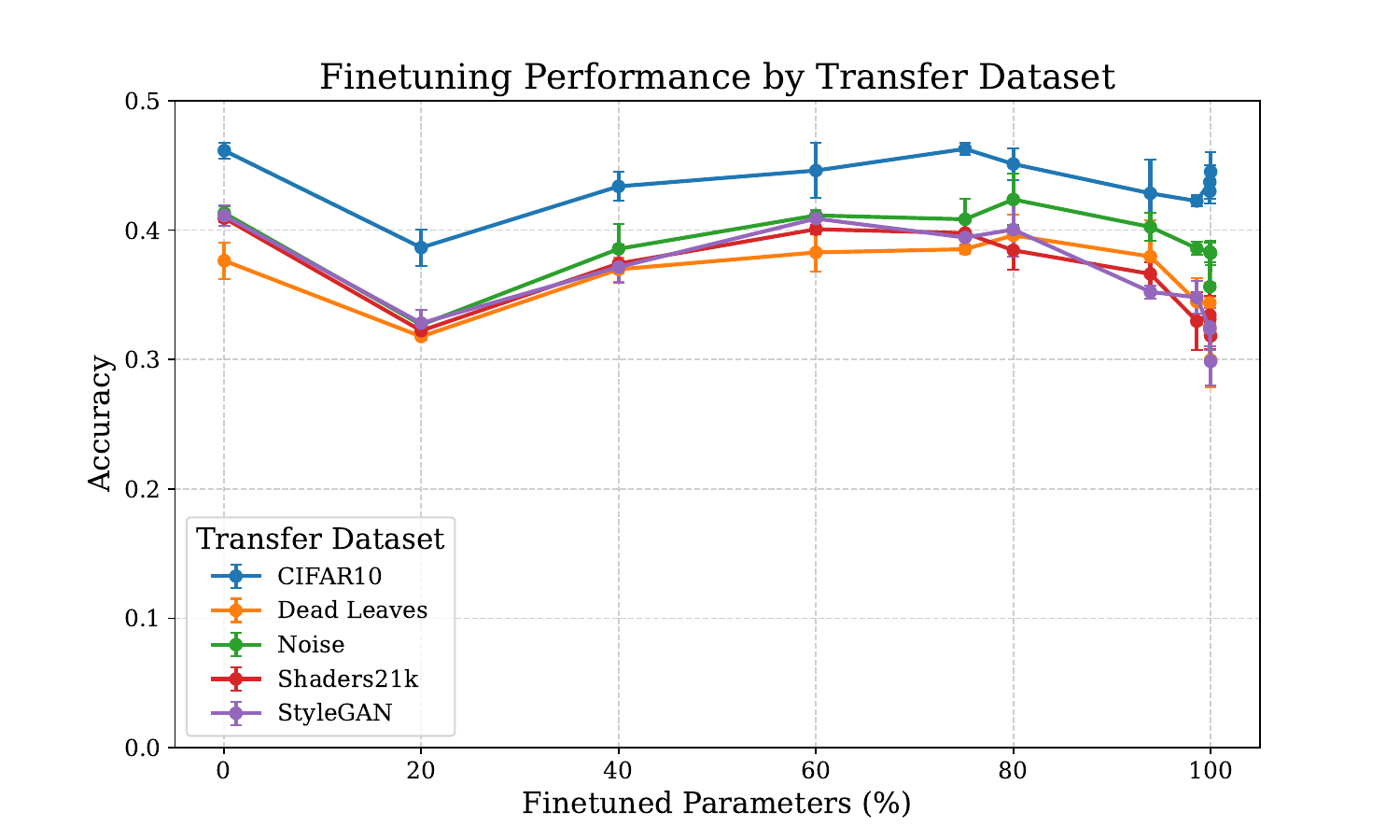}
    \caption{CIFAR10}
    \label{fig:ablation_finetuning_CIFAR}
  \end{subfigure}
  \caption{\text{Fine-tuning only the last layer of the student provides overall the best performance.}
  We analyze the accuracy of the student when fine-tuning different percentages of the last parameters of the student model.}
  \label{fig:ablation_finetuning}
\end{figure}

\textbf{Fine-tuning only the last layer provides the best performance.} We vary the fraction of parameters during fine-tuning, always starting from the last layer on the ResNet18 architecture. We report the average student validation accuracy, trained on Gaussian noise, across five different random seeds. For the \textbf{student model} evaluation we present our results on the MNIST and CIFAR10 datasets in \Cref{fig:ablation_finetuning}. Our results show that across both datasets, the student achieves the highest accuracy for all transfer setups when only the last fully connected layer, corresponding to 0.5\% of the student's parameters, is fine-tuned. This finding aligns with our insights suggesting that the stronger alignment between teachers and students with minimal student adaptations yields highest performance benefits. 

We additionally analyze the behavior of the student when fine-tuning larger parts of the teachers, or of both teachers and student, completing the ablation on the CIFAR10 dataset. The results in \Cref{tab:ablation_finetuning_teachers} show that \ours achieves peak performance if in both the teacher and student model only the last layer is fine-tuned.  

\begin{table}[ht]

\resizebox{\columnwidth}{!}{
\begin{tabular}{ccccccc}
\toprule
Fine-tuned Parameters (\%) & 0.5 & 20 & 40 & 60 & 80 & 100 \\
\midrule
Student fine-tuning & \textbf{43.32 $\pm$ 0.83} & 32.58 $\pm$ 0.66 & 39.61 $\pm$ 1.81 & 39.43 $\pm$ 0.77 & 40.54 $\pm$ 1.55 & 35.04 $\pm$ 2.31 \\
Student and Teacher fine-tuning & \textbf{43.32 $\pm$ 0.83} & 25.58 $\pm$ 1.37 & 32.45 $\pm$ 0.37 & 35.93 $\pm$ 2.83 & 37.42 $\pm$ 0.96 & 26.97 $\pm$ 1.19 \\
Teacher fine-tuning & \textbf{43.32 $\pm$ 0.83} & 31.29 $\pm$ 2.19 & 35.17 $\pm$ 2.68 & 36.58 $\pm$  0.97 & 38.16 $\pm$ 0.87 & 26.58 $\pm$ 1.85\\
\bottomrule
\end{tabular}
}
\caption{\text{Fine-tuning only the last layer of student and teachers leads to the best performance with \ours.} We analyze the student model validation accuracy across five random seeds for the CIFAR10 dataset with ResNet18, when using Gaussian noise for the knowledge transfer.}
\label{tab:ablation_finetuning_teachers}
\end{table}

\subsection{Choice of Transfer Data}

\begin{figure}[H]
  \begin{subfigure}[b]{0.45\linewidth}
    \includegraphics[width=\linewidth]{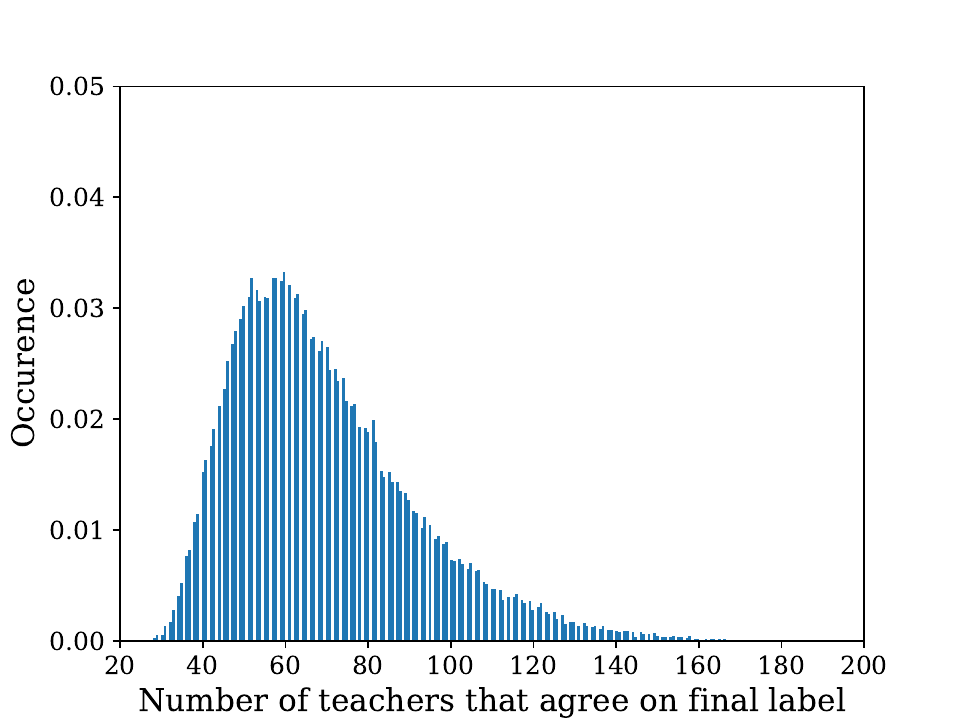}
    \caption{Consensus density plot for teachers on Gaussian noise with different initializations of weights. $\mu = 69.3,\ \sigma = 22.19$.} \label{fig:consensus_a_app}
  \end{subfigure}%
  \hspace*{\fill} 
  \begin{subfigure}{0.45\linewidth}
    \includegraphics[width=\linewidth]{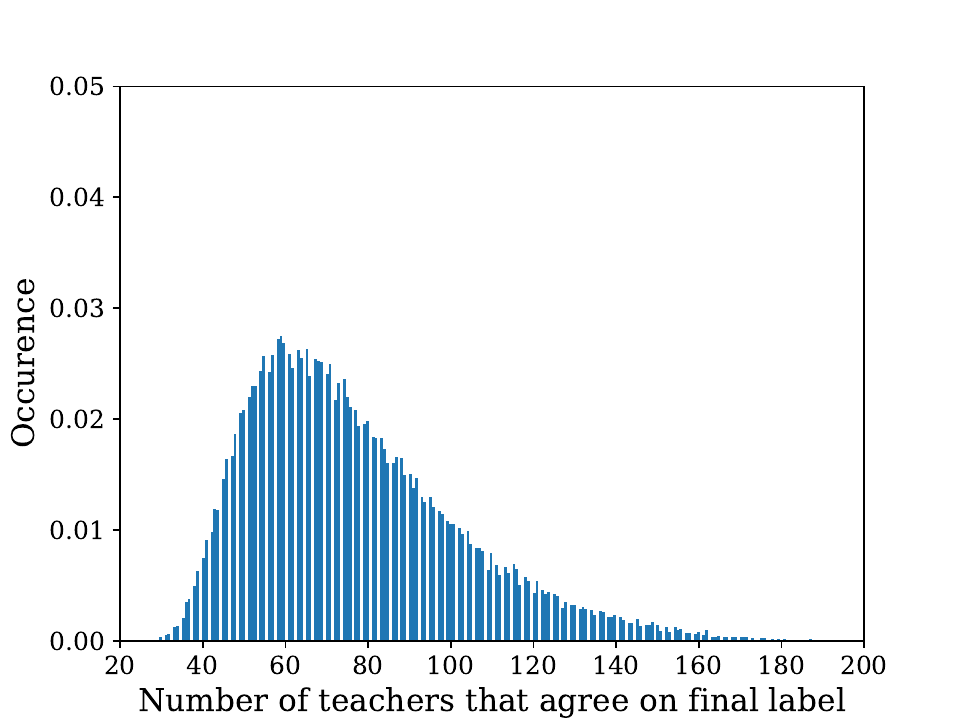}
    \caption{Consensus density plot for teachers on Gaussian noise with the same initialization of weights. $\mu = 76.88,\ \sigma = 25.5$} \label{fig:consensus_b_app}
  \end{subfigure}%
  \\  %
  \begin{subfigure}{0.45\linewidth}
    \includegraphics[width=\linewidth]{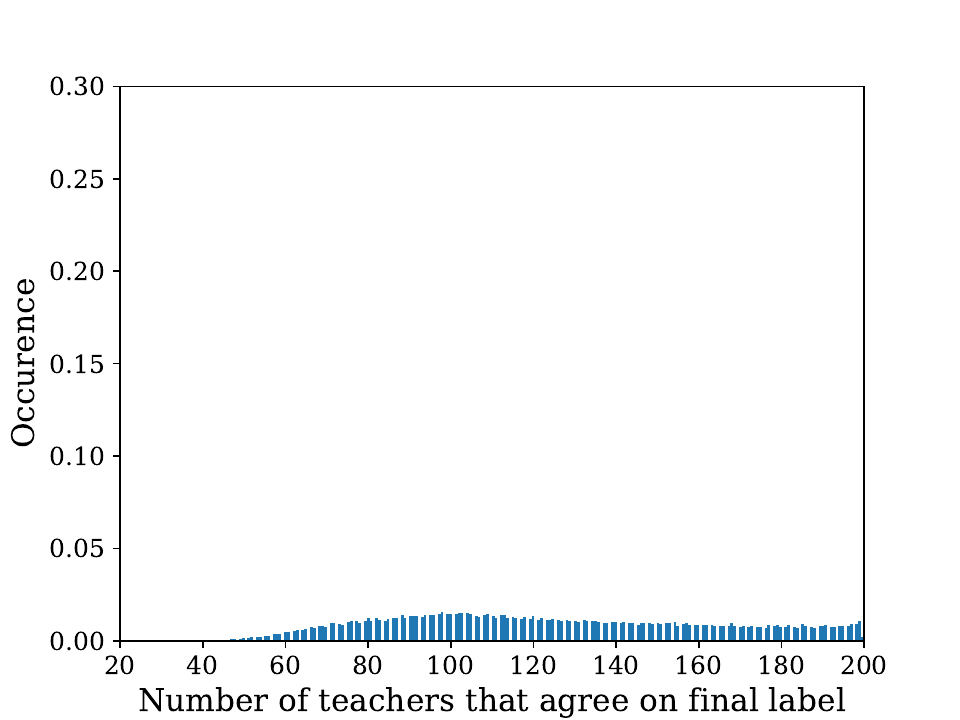}
    \caption{Consensus density plot for \ours teachers on Gaussian noise. $\mu = 124.3, \sigma = 38.8$} \label{fig:consensus_e_app}
  \end{subfigure}%
  \hspace*{\fill}
  \begin{subfigure}{0.45\linewidth}
    \includegraphics[width=\linewidth]{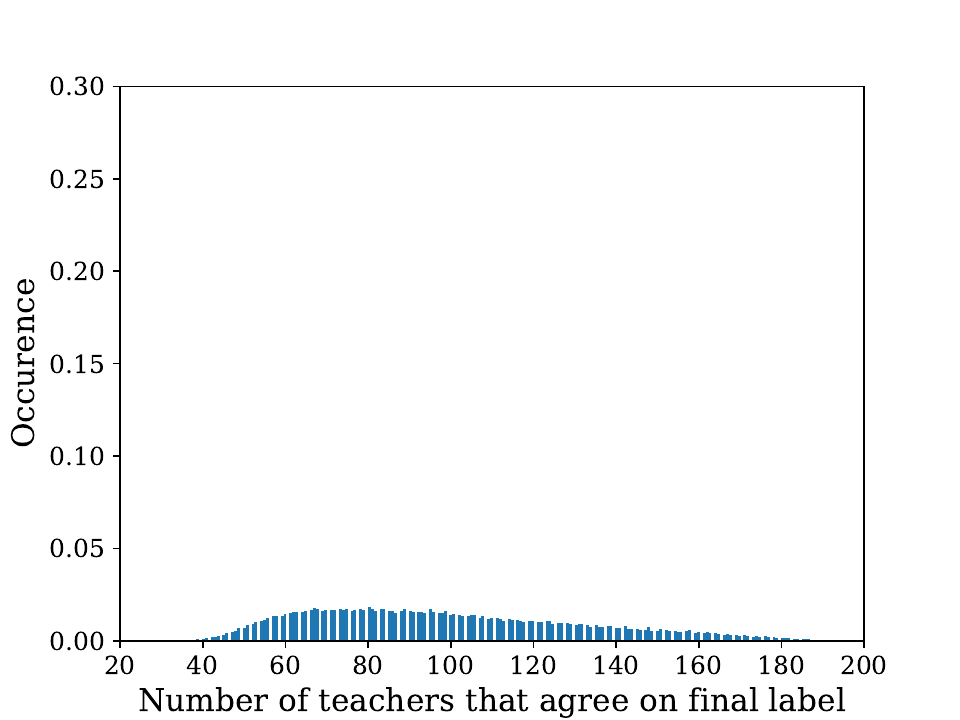}
    \caption{Consensus density plot for teachers on public FashionMNIST data with the same initialization of weights. $\mu = 98.6,\ \sigma = 32.8$} \label{fig:consensus_c_app}
  \end{subfigure}%
  \\
  \centering
  \begin{subfigure}{0.45\linewidth}
    \includegraphics[width=\linewidth]{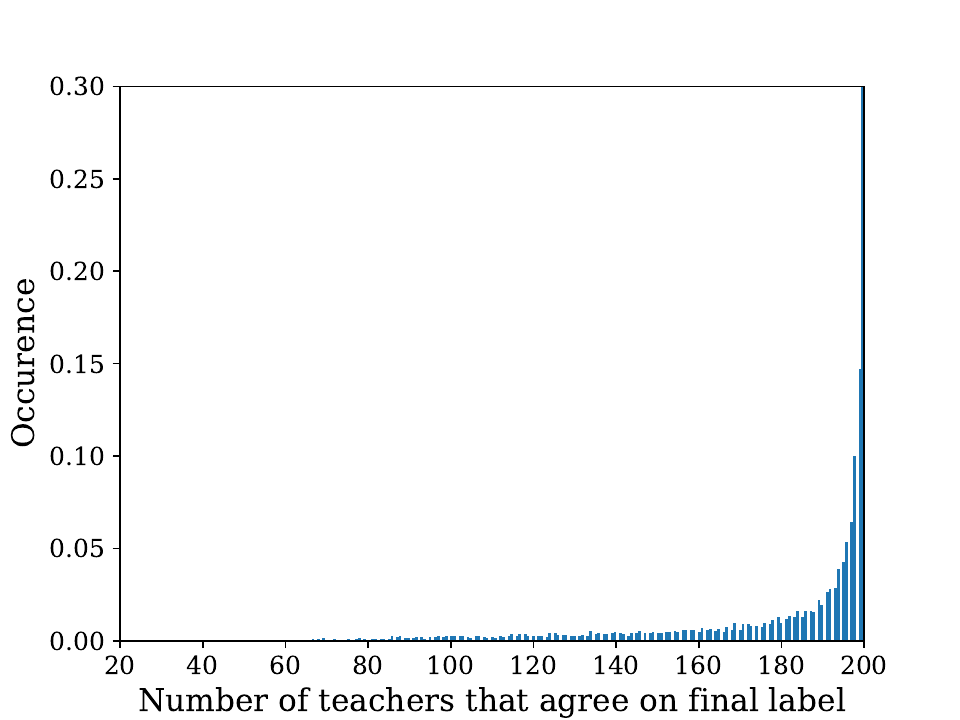}
    \caption{Consensus density plot for teachers on public MNIST data with the same initialization of weights. $\mu = 181.29,\ \sigma = 29.4$} \label{fig:consensus_d_app}
  \end{subfigure}%
  
\caption{\textbf{A full comparison between the consensus density of teachers.} $\mu$ is the mean number of teachers that agree on a given label and $\sigma$ is the standard deviation of the number. We use 200 teachers and the current statistics.
We observe that significantly fewer teachers with different initial weights ($\mu=69.3$ in plot a) agree on a label compared to teachers initialized with the same weights ($\mu=76.88$ in plot b).}
\label{fig:consensus_compare_app}
\end{figure}

We provide a full comparison between the consensus density of teachers in~\Cref{fig:consensus_compare_app}. We find that initializing the teachers with the same weights increases the overall consensus, as can be seen in~\Cref{fig:consensus_a_app} and ~\Cref{fig:consensus_b_app}. The effect is more pronounced in the teachers with the same backbone as is the case in \ours and \oursC, as can be seen in~\Cref{fig:consensus_e_app}. In this setting, the alignment between the internal behavior of the teachers further amplifies the consensus. Higher consensus directly reduces the privacy cost per query and enables more queries to be answered, ultimately enhancing the knowledge transfer in the \ours and \oursC framework.

\subsection{Choice of Pretraining Data}\label{app:pretraining_choice}

Selecting the optimal pretraining datasets can be performed by a two-stage process. First, following prior work~\citep{baradad2022procedural}, which showed that Fréchet Inception Distance (FID) is correlated with downstream performance, FID can be used as a selection criterion. Second, one can perform an extensive evaluation and choose the dataset achieving the highest average teacher or student accuracy. In \Cref{tab:fid_guidance} we computed the FID score on 50,000 samples for CheXpert and Histopathologic Cancer and compared the score with the final utility of the models pretrained with the respective dataset. Our results show that lower FID generally correlates with higher final utility, confirming FID as a practical proxy for synthetic dataset selection. While FID alone cannot fully predict final student accuracy, it reliably identifies strong candidate datasets and substantially narrows the search space, making it a valuable first step in the selection process.

\begin{table}[h]
\centering

\begin{tabular}{lccc}
\toprule
\textbf{Dataset} & \textbf{Dead Leaves} & \textbf{Shaders21k} & \textbf{StyleGAN} \\
\toprule
CheXpert & 24.76 $\mid$ 73.12 $\pm$ 0.77 & 33.49 $\mid$ 68.59 $\pm$ 2.46 & 25.25 $\mid$ 66.73 $\pm$ 2.53 \\
Histopathologic Cancer & 31.10 $\mid$ 77.79 $\pm$ 0.39 & 32.29 $\mid$ 81.68 $\pm$ 0.39 & 47.79 $\mid$ 78.03 $\pm$ 0.73 \\
\bottomrule
\end{tabular}
\caption{\text{FID can be used as guidance for selecting the synthetic dataset.} We compute the FID on 50k samples between the synthetic and private dataset and show the final student model utility when pretrained with that dataset.}
\label{tab:fid_guidance}
\end{table}

\Cref{tab:pre_training_choice} shows the comparison between selecting the synthetic data (StyleGAN) for pretraining and OOD public data (Fashion MNIST). We follow the same setup as in our main experiments in \Cref{fig:schematic_overview} and simply replace the pretraining data. The results clearly show that synthetic data outperforms the public OOD data across all transfer datasets, therefore empirically supporting the choice of synthetic data for pretraining.

\begin{table}[h]
\centering

\resizebox{1.0\linewidth}{!}{
\begin{tabular}{lcccccc}
\toprule
\makecell{\textbf{Transfer Dataset} \\ \textbf{Pretraining Dataset}} 
& \textbf{Noise} & \textbf{DeadLeaves} & \textbf{Fractal} 
& \textbf{StyleGAN} & \textbf{Shaders} & \textbf{FMNIST} \\
\midrule
StyleGAN-pretrained & 90.18 $\pm$ 0.11 & 89.57 $\pm$ 0.77 & 89.19 $\pm$ 0.38 & 89.59 $\pm$ 0.69 & 88.99 $\pm$ 0.17 & 85.87 $\pm$ 0.32 \\
FMNIST-pretrained   & 87.91 $\pm$ 0.49 & 87.64 $\pm$ 0.49 & 88.38 $\pm$ 0.51 & 87.58 $\pm$ 0.42 & 87.0 $\pm$ 0.53  & 85.31 $\pm$ 0.71 \\
\bottomrule
\end{tabular}
}
\caption{\text{Synthetic data can outperform public OOD data.} We evaluate student utility (\%) for the private MNIST task, when pretrained on synthetic data or FMNIST data.}
\label{tab:pre_training_choice}
\end{table}

We additionally expand this ablation to CIFAR10 with an ImageNet-pretrained model (\Cref{tab:imagenet_pretraining}). At the native CIFAR10 resolution of 32$\times$32, ImageNet features degrade and Shaders21k performs better. When upsampling CIFAR10 to the ImageNet resolution of 224$\times$224, ImageNet pretraining reaches 55.56\%. However, ImageNet is a large collection of real natural images that overlaps with the CIFAR10 classes, whereas programmatically generated data requires no real data.

\begin{table}[h]
\centering
\begin{tabular}{lcc}
\toprule
\textbf{Pretraining} & \textbf{Resolution} & \textbf{Gaussian Noise} \\
\midrule
ImageNet   & 32$\times$32   & $22.79\pm0.66$ \\
ImageNet   & 224$\times$224 & $55.56\pm1.15$ \\
Shaders21k & 32$\times$32   & $41.31\pm1.38$ \\
\bottomrule
\end{tabular}
\caption{Student accuracy (\%) for the private CIFAR10 task when pretrained on synthetic data or ImageNet and transferring with Gaussian noise.}
\label{tab:imagenet_pretraining}
\end{table}

\subsection{Comparison to DP-SGD}
\label{app:dpsgd}

\Cref{tab:dpsgd} shows the comparison between \ours, PATE and DP-SGD in a centralized private setting with no available public data. The results highlight that in the centralized setting, when all data can be pooled, well-tuned DP-SGD can outperform \ours. However, our contribution is orthogonal: \ours enables PATE-style DP learning exactly in distributed regimes where DP-SGD is not applicable (only labels can be shared, no access to pooled gradients, no public in-distribution data).

\begin{table}[ht]
\centering
\small
\begin{tabular}{ccccc}
\toprule
 & PATE & \ours & DP-SGD & PATE (public data) \\
\midrule
MNIST & 25.33\% & 89.57\% & 96.85\% & 96.52\% \\
CIFAR10 & 17.78\% & 40.56\% & 42.60\% & 30.36\%\\
TissueMNIST & 38.53\% & 48.79\% & 51.64\% & 52.73\% \\
\bottomrule
\end{tabular}
\vskip -0.1in
\caption{We compare DP-SGD with PATE and \ours in a setting \textbf{without} public data. For the different private datasets with $\varepsilon = 6, \delta = 10^{-5}$ for MNIST and $\varepsilon = 10, \delta = 10^{-5}$ for CIFAR10 and TissueMNIST, with StyleGAN (MNIST, TissueMNIST) and Shaders21k (CIFAR10) as transfer data.}
\label{tab:dpsgd}
\end{table}

\begin{table}[H]
    \centering
    \begin{tabular}{ccc}
    \toprule
         Year & $\varepsilon$ & Accuracy (\%)\\
         \midrule
         Naive Version & 10 & 42.6 \\
         2016~\citep{abadi2016deep} & 8 & $73^*$ \\
         2021~\citep{pmlr-v139-yu21f} & 8 & $63.4$ \\
         2021~\citep{Papernot_Thakurta_Song_Chien_Erlingsson_2021} & 7 & $63.84$ \\
         2022~\citep{klause2022differentiallyprivatetrainingresidual} & 7.5 & $71.7$ \\
         2022~\citep{de2022unlockinghighaccuracydifferentiallyprivate} & 8 & $81.4$ \\
         2022~\citep{mehta2023differentially} & 8 & $97.4^*$ \\
         \bottomrule
    \end{tabular}
    \caption{Progression of DP-SGD state-of-the-art on CIFAR-10. Each row introduces a distinct algorithmic improvement. $^*$Pretrained model.}
    \label{tab:dpsgd_optims}
\end{table}

The DP-SGD numbers in ~\Cref{tab:dpsgd} use a standard DP-SGD configuration and the same architectures that we use for PATE and \ours; they are not state-of-the-art DP-SGD numbers. A long line of work has substantially improved DP-SGD over the original implementation. We provide an overview of the progression of DP-SGD SoTA on CIFAR10 in \Cref{tab:dpsgd_optims}. These works have carefully tuned the hyperparameters and model architecture~\citep{de2022unlockinghighaccuracydifferentiallyprivate, mehta2023differentially} and introduced other improvements, to enhance DP-SGD.

\renewcommand{\mycolspace}{0.8pt}
\addtolength{\tabcolsep}{-\mycolspace} 
\begin{table}[ht]
    \centering
    \small
    \begin{tabular}{lccccc}\toprule
    \textbf{Method (format)} & \textbf{Compute} & \textbf{Model} & \textbf{Batch Size} & \textbf{Forward pass (sec)} \\
    \midrule
    CaPC (encrypt N=8k) & CPU &  CryptoNet-ReLU & 1 & $14.22\pm0.11$ \\
    CaPC (encrypt N=16k) & CPU &  CryptoNet-ReLU & 1 & $29.46\pm2.34$ \\
    CaPC (encrypt N=32k) & CPU &  CryptoNet-ReLU & 1 & $57.26\pm0.39$ \\
    \oursC (plain) & CPU &  CryptoNet-ReLU & 1 & $0.00038\pm0.0006$ \\
    \midrule
    \oursC (plain) & GPU  & CryptoNet-ReLU & 1 & $0.00017\pm0.0008$ \\
    \oursC (plain) & GPU &  ResNet10 & 1 & $0.0027\pm0.0066$ \\
    \oursC (plain) & GPU &  ResNet10 & 32 & $0.0045\pm0.0075$ \\
    \oursC (plain) & GPU &  ResNet18 & 1 & $0.0041\pm0.0065$ \\
    \oursC (plain) & GPU & ResNet18 & 32 & $0.0048\pm0.0049$ \\
    \bottomrule
    \end{tabular}
    \caption{The standard inference in \oursC is orders of magnitude faster than private inference in CaPC. We measure the wall-clock time (sec) for private inference in CaPC vs standard inference in \oursC. We vary the modulus range, $N$, which denotes the maximum value of a given plain text number, to increase the maximum security level possible in CaPC (based on its HE-transformer library~\citep{boemer2020mp2ml}, which supports private inference only on CPUs). We use the CryptoNet-ReLU model provided by HE-transformer and standard ResNet10 and ResNet18 architectures.}
    \label{tab:confidentiality-overhead}
\end{table}
\addtolength{\tabcolsep}{\mycolspace}

\subsection{\oursC improves inference}

In \Cref{tab:confidentiality-overhead} we show that our \oursC, which can perform standard inference on GPU, is orders of magnitude faster than CaPC, which has to perform costly encrypted inference on CPU. We detail the experimental setting in \Cref{app:capc}.

\subsection{Medical Metrics}
\Cref{tab:medical_metrics} reports class-imbalance-aware metrics for the medical tasks. \ours exceeds the majority-class baseline on all datasets and achieves an AUROC well above 0.5, whereas PATE without public data stays close to or below chance.

\begin{table}[H]
\centering
\begin{tabular}{lccc}
\toprule
 & \textbf{Histopathologic} & \textbf{CheXpert} & \textbf{TissueMNIST} \\
\midrule
Majority class & 59.49 & 57.92 & 32.07 \\
\ours Accuracy & $81.68\pm0.39$ & $68.59\pm2.46$ & $48.79$ \\
\ours Balanced Acc. & $78.19\pm0.60$ & $71.47\pm1.36$ & $26.17\pm0.10$ \\
\ours AUROC & $0.881\pm0.005$ & $0.769\pm0.018$ & $0.754\pm0.006$ \\
\ours Sensitivity & $65.14\pm1.85$ & $72.82\pm1.64$ & -- \\
\ours Specificity & $91.23\pm0.93$ & $70.12\pm2.44$ & -- \\
\midrule
PATE AUROC & $0.457\pm0.028$ & $0.488\pm0.057$ & $0.716\pm0.012$ \\
\bottomrule
\end{tabular}
\caption{\textbf{Medical metrics.} Transfer with Gaussian noise (StyleGAN for TissueMNIST), 5 seeds. Sensitivity and specificity for the positive class (Tumor, Lung Opacity). TissueMNIST is multi-class, so we omit them.}
\label{tab:medical_metrics}
\end{table}

\section{Extended Background}

\subsection{Differential Privacy}\label{app:DP}

($\varepsilon, \delta$)-Differential Privacy (DP) is defined for a randomized mechanism $M$, two neighboring datasets $D$ and $D'$, differing in a single data point, and for any set of outputs $S$ as: 
$$\text{Pr}[M(D) \in S] \le e^{\varepsilon} \cdot \text{Pr}[M(D')\in S] + \delta.$$ 
Intuitively $\varepsilon$ controls the distinguishability between outputs on neighboring datasets, where a smaller $\varepsilon$ implies stronger privacy. The $\delta$ parameter controls for potential privacy violations.

\subsection{PATE}\label{app:PATE}

\begin{figure}[ht]
    \centering
    \includegraphics[width=0.8\linewidth]{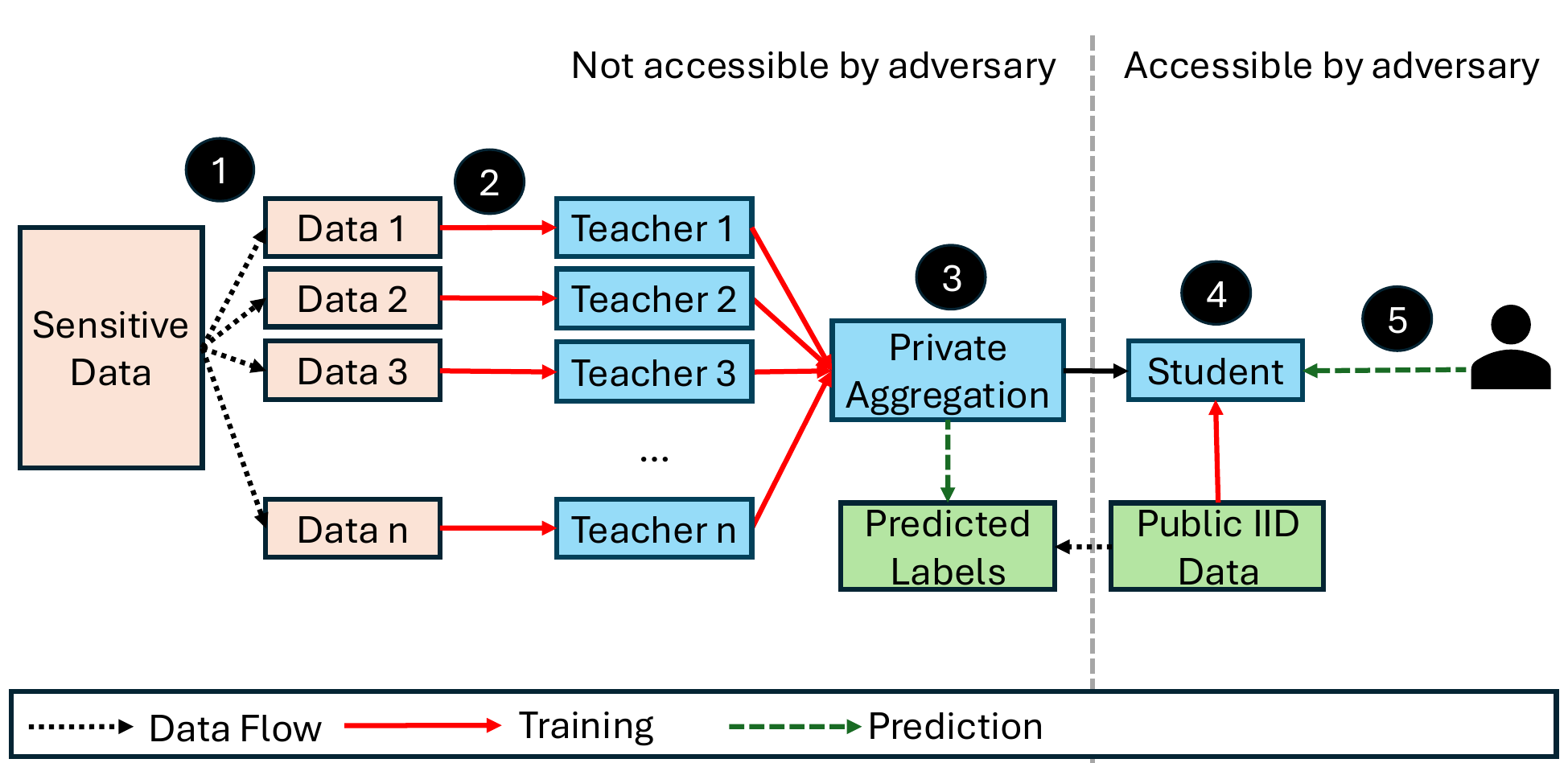}
    \caption{Overview of the PATE framework (taken from~\citep{papernot2018scalable}). 
    \encircle{1} The private sensitive data is divided into partitions (in a mathematical sense, where there are no overlaps between the data partitions). \encircle{2} An ensemble of teachers is trained on disjoint subsets of the sensitive data. \encircle{3} The unlabeled public data from the same distribution as the sensitive data (IID) is queried against the teacher ensemble to obtain the predictions of noisy labels. \encircle{4} A student model is trained on public data labeled using the teacher ensemble. \encircle{5} The student model is publicly queried.
    }
    \label{fig:pate_framework}
\end{figure}

The Private Aggregation of Teacher Ensembles (PATE)~\citep{paper_pate1, papernot2018scalable} framework, visualized in \Cref{fig:pate_framework}, protects the privacy of training data by transferring knowledge from an ensemble of teacher models to a student model. The privacy of the teacher training data is protected under DP guarantees. 

The private training data is split into $n$ disjoint subsets, where $n$ is the number of teachers. Then every teacher is trained independently on a single subset. During inference, every teacher predicts a label. 
To protect the privacy of the teacher training data during prediction, a private aggregation is performed. The intuition behind the aggregation is that when there is a strong consensus among teachers, then the label does not depend on a single teacher and thus not on a single data point. Hence the collective prediction is intuitively private. To provide DP guarantees, the aggregation mechanism adds carefully calibrated Gaussian noise to the vote count histogram of the aggregated teacher votes and then returns the label with the highest number of votes. This noisy vote aggregation is the Gaussian NoisyMax (GNMax).

An improvement over the naive GNMax aggregation is the Confident-GNMax, which filters out queries for which teachers do not have high consensus. First the algorithm checks if the plurality vote crosses a threshold T. Privacy is enforced by adding Gaussian noise with a variance of $\sigma_{1}^{2}$, which is much higher compared to the noise added in the usual GNMax mechanism afterwards, which has variance $\sigma_{2}^{2}$. For queries that don't pass the threshold $\bot$ is returned. 

The final step in PATE is the training of a student model via knowledge transfer using \textit{unlabeled} \textbf{public} data. Every answered query by the teacher ensemble increases the incurred privacy cost. After supervised training, the student can then be made public without incurring additional privacy cost on the private data, as it has only seen the public data and privacy-preserving labels. 

\subsection{Privacy Analysis for PATE}\label{app:pate_privacy_analysis}

Here we provide some of the theorems and propositions needed for the privacy analysis of the GNMax mechanism proposed by~\citet{papernot2018scalable} and used by~\citet{capc2021iclr}, \ours and \oursC. The proofs will not be repeated here, but can be seen in~\citep{papernot2018scalable}.

\textbf{Teacher models:} Each teacher is trained independently on a subset of the private data. The data is partitioned such that no pair of teachers will have trained on overlapping data. 

\textbf{Aggregation mechanism:} The GNMax aggregation mechanism is defined as:
\[
\mathcal{M}_\sigma(x) \triangleq \text{argmax}_{i}\{n_i(x) + \mathcal{N}(0, \sigma^2)\},
\]
where for a sample $x$ and classes $1$ to $m$, $f_j(x)$ denotes the $j$-th teacher model's prediction and $n_i(x)$ denotes the vote count for the $i$-th class (\ie $n_i(x) = |\{j:f_j(x) = i\}|$). \citet{papernot2018scalable} use a data-dependent analysis for the GNMax using \Cref{theom:pate_gnmax} in conjunction with \Cref{prop:pate_erfc}.

\begin{proposition}
The GNMax aggregator $\mathcal{M}_\sigma$ guarantees $\left( \lambda, \lambda/\sigma^2  \right)$-RDP for all $\lambda \ge 1$.
\end{proposition}

\begin{proposition}\label{prop:pate_erfc}
    For a GNMax aggregator $\mathcal{M}_\sigma$ the teachers' vote histogram $\bar{n} = (n_1, \dots, n_m)$, and for any $i^* \in [m]$, we have 
    \[
    \mathbf{Pr}[\mathcal{M}_\sigma(D) \neq i^*] \le q(\bar{n}),
    \]
    where
    \[
    q(\bar{n}) \triangleq \frac{1}{2} \sum_{i\neq i^*} \textnormal{erfc} \left( \frac{n_{i^*} - n_i}{2\sigma} \right).
    \]
\end{proposition}

\begin{theorem}\label{theom:pate_gnmax}
    Let $\mathcal{M}$ be a randomized algorithm with $(\mu_1, \varepsilon_1)$-RDP and $(\mu_2, \varepsilon_2)$-RDP guarantees and suppose there exists a likely outcome $i^*$ given a dataset $D$ and a bound $\tilde{q} \le 1$ such that $\tilde{q} \ge \mathbf{Pr}[\mathcal{M}(D) \neq i^*]$. Additionally suppose that $\lambda \le \mu_1$ and $\tilde{q} \le \textnormal{exp}((\mu_2 - 1)\varepsilon_2) / \left( \frac{\mu_1}{\mu_1 -1} \cdot \frac{\mu_2}{\mu_2 -1} \right)^{\mu_2}.$ Then, for any neighboring dataset $D'$ of $D$ we have: 
    \[
    D_\lambda(\mathcal{M}(D)||\mathcal{M}(D')) \le \frac{1}{\lambda - 1} \log \left(  (1-\tilde{q}) \cdot \bm{A}(\tilde{q}, \mu_2, \varepsilon_2)^{\lambda -1 } + \tilde{q} \cdot \bm{B}(\tilde{q}, \mu_1, \varepsilon_1)^{\lambda -1} \right),
    \]
    where $\bm{A}(\tilde{q}, \mu_2, \varepsilon_2) \triangleq (1- \tilde{q}) / \left( 1 - (\tilde{q}e^{\varepsilon_2})^{\frac{\mu_2 -1}{\mu_2}} \right)$ and $\bm{B}(\tilde{q}, \mu_1, \varepsilon_1) \triangleq e^{\varepsilon_1} / \tilde{q}^{\frac{1}{\mu_1 -1}}$.
\end{theorem}

\textbf{Privacy Impact of data-free KD.} Privacy in \ours is enforced entirely by the noisy aggregation over teacher votes, whose per-query sensitivity is fixed at one vote per teacher regardless of how each teacher computes that vote. Replacing original with current statistics changes the value of a vote but not this sensitivity, so the RDP accounting of Confident-GNMax~\citep{papernot2018scalable} is unchanged. Student training then sees only synthetic inputs paired with already-privatized labels and is differentially private by the post-processing property.

\subsection{CaPC}
\label{app:CaPC}
\begin{figure}[ht]
    \centering
    \includegraphics[width=0.7\linewidth]{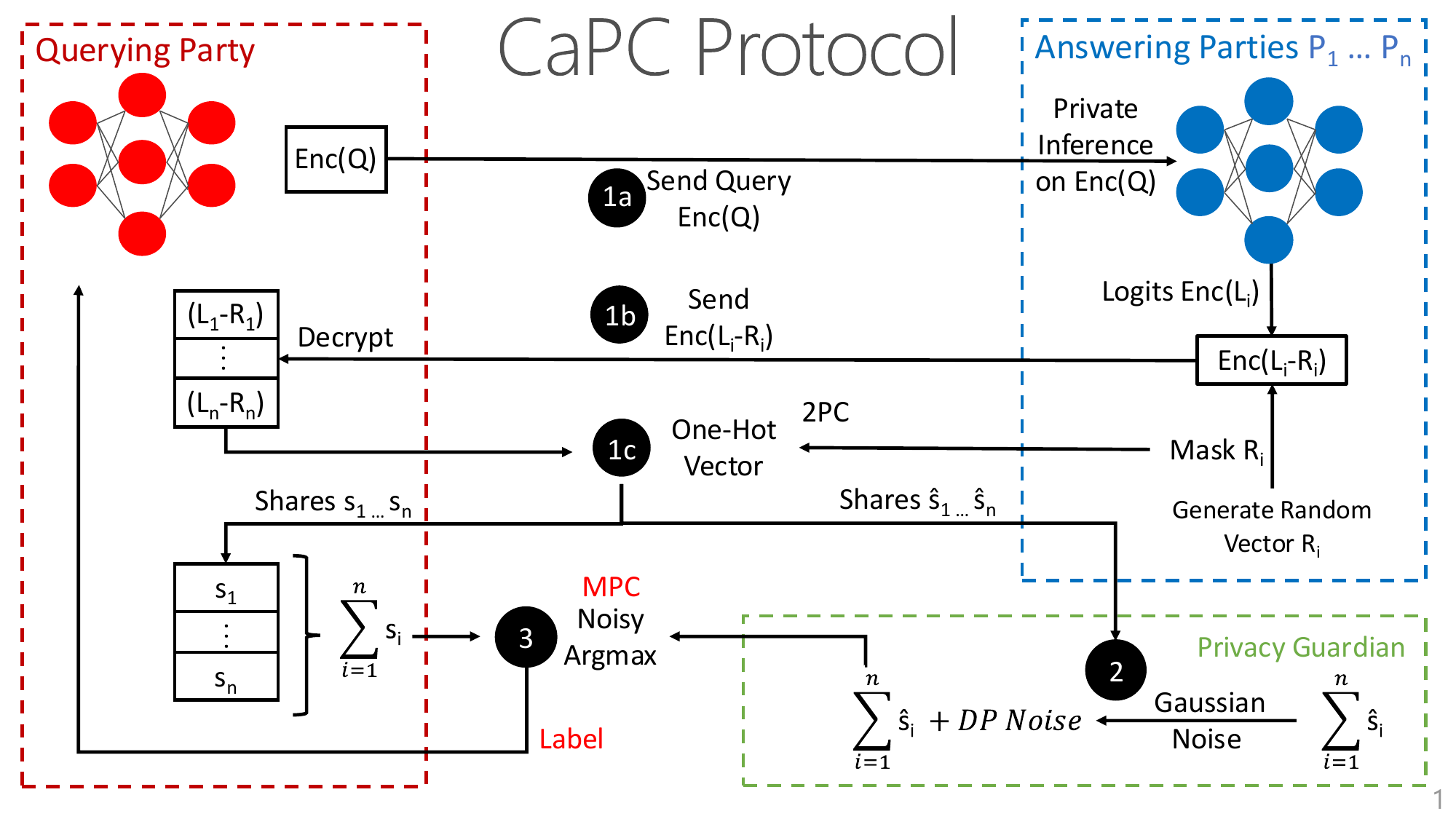}
    \caption{Overview of the CaPC protocol (taken from~\citep{capc2021iclr}). \encircle{1a} Querying party $\mathcal{P}_{i_*}$ sends encrypted query $Q$ to each answering party $\mathcal{P}_i$, $i\neq i_*$. Each $\mathcal{P}_i$ engages in a secure 2-party computation protocol to evaluate ${\sf Enc}(Q)$ on the model $\mathcal{M}_i$ and outputs encrypted logits ${\sf Enc}(\bm L_i)$. \encircle{1b} Each answering party, $\mathcal{P}_i$, generates a random vector $ {\bm R}_i$, and sends ${\sf Enc}(\bm L_i - {\bm R}_i)$ to the querying party, $\mathcal{P}_{i_*}$, who decrypts to get $\bm L_i - {\bm R}_i$. \encircle{1c} Each answering party $\mathcal{P}_i$ runs Yao's garbled circuit protocol ($Y_i$) with querying party $\mathcal{P}_{i_*}$ to get $\bm s_i$ for $\mathcal{P}_{i_*}$ and $\hat {\bm s}_i$ for $\mathcal{P}_i$ s.t. $\bm s_i$ $+$ $\hat {\bm s}_i$ is the one-hot encoding of argmax of logits. \encircle{~2~} Each answering party sends $\hat {\bm s}_i$ to the privacy guardian. The privacy guardian sums  $\hat {\bm s}_i$ from each $\mathcal{P}_i$ and adds Gaussian noise for DP. The querying party sums $\bm s_i$ from each $Y_i$ computation. \encircle{~3~} The privacy guardian and the querying party run Yao's garbled circuit $Y_s$ to obtain the Confident-GNMax of querying party and PG's noisy share. The label is output to the querying party.}
    \label{fig:capc_protocol}
\end{figure}

The Confidential and Private Collaborative (CaPC) learning~\citep{capc2021iclr} provides DP-guarantees for federated learning in a collaborative setting. We present the CaPC protocol, following~\citep{capc2021iclr} in \Cref{fig:capc_protocol}. It leverages multi-party computation (MPC)~\citep{yao_mpc_1986}, homomorphic encryption (HE) and other techniques in combination with privately aggregated teacher models, with a privacy accounting following the PATE framework.

\textbf{Homomorphic encryption.} HE defines an encryption scheme such that the encryption and decryption functions are homomorphic between plaintext and ciphertext spaces, i.e. all computations can be performed on either the plain- or ciphertext and have the same outcome.

\textbf{Secret sharing.} Secret sharing denotes a scheme where a datum, the secret, is divided into parts across different parties, such that each party only has one part of the secret. The secret can only be recovered if a certain number of parties combine their shares. 

\textbf{Multi-party computation.} Secure MPC has the goal to create a method, such that parties can jointly compute a function over their inputs, while keeping those inputs private. This concept is most important in CaPC, as we want to ensure the privacy of each unlabeled private sample. The specialized MPC in CaPC is used to securely evaluate a private ML model on private data. HE and Yao's garbled-circuit protocol is used for confidential two-party deep learning inference. Then noise is added to provide DP guarantees, and finally the querying party and the privacy guardian run Yao's garbled circuit to obtain the argmax for the querying party. 

\subsection{Data-Free Knowledge Transfer}\label{app:datafreekd}

Using data from a different distribution as input data results in a shift of the activations in a neural network. This shift was defined as the covariate shift. To tackle the problem, \citet{paper_noise_free_KD} use the batch norm layers and mitigate the covariate shift by normalizing the current batch according to the mean and standard deviation of the current batch. 

Consider the case of a BatchNorm layer placed after a hidden layer $\mathcal{H}$ within a neural network trained on the original dataset $D$. Let $B$ represent a batch of images sampled from $D$, $G$ a batch of random samples from a Gaussian distribution, $\boldsymbol{h}$ be the vector of activations for some neuron $n$ belonging to $\mathcal{H}$, $m$ be the batch size and $P(\boldsymbol{h})$ be the activation distribution of neuron $n$ over the batch. Due to the covariate shift, \citet{paper_noise_free_KD} observe that: $P(\boldsymbol{h}|G) \neq P(\boldsymbol{h}|B)$. Generally in inference the \os $(\mu_r, \sigma_r)$ are used to calculate the normalized activations $\bar{\boldsymbol{h}}$ and the learned parameters $(\gamma, \beta)$ to calculate the scaled activations $\hat{\boldsymbol{h}}$. This leads to: 
\begin{equation*}
     P(\bar{\boldsymbol{h}}|G, \mu_r, \sigma_r) \neq P(\bar{\boldsymbol{h}}|B, \mu_r, \sigma_r)\\     
\end{equation*}
\begin{equation*}
    \text{Thus, }P(\hat{\boldsymbol{h}}|G, \mu_r, \sigma_r, \gamma, \beta) \neq P(\hat{\boldsymbol{h}}|B, \mu_r, \sigma_r, \gamma, \beta)
\end{equation*}    

However if the current batch statistics $(\mu_B, \sigma_B)$ are used for the normalization step, then this aligns the two different distributions, such that even though $P(\boldsymbol{h}|G) \neq P(\boldsymbol{h}|B)$ holds true: 

\begin{align*}
     P(\bar{\boldsymbol{h}}|G, \mu_B, \sigma_B) &= P(\bar{\boldsymbol{h}}|B, \mu_B, \sigma_B)\\     
    &\approx \mathcal{N}(0, 1)
\end{align*}

\begin{equation*}
    \text{Hence, }P(\hat{\boldsymbol{h}}|G, \mu_B, \sigma_B, \gamma, \beta) = P(\hat{\boldsymbol{h}}|B, \mu_B, \sigma_B, \gamma, \beta)
\end{equation*}    

This approach reduces the covariate shift due to a different input distribution from the expected one at every BatchNorm layer in the network.

\section{Details on \oursC}
\label{app:distributedCaPC}

\begin{figure}[t]
    \centering
    \includegraphics[width = 0.9\linewidth]{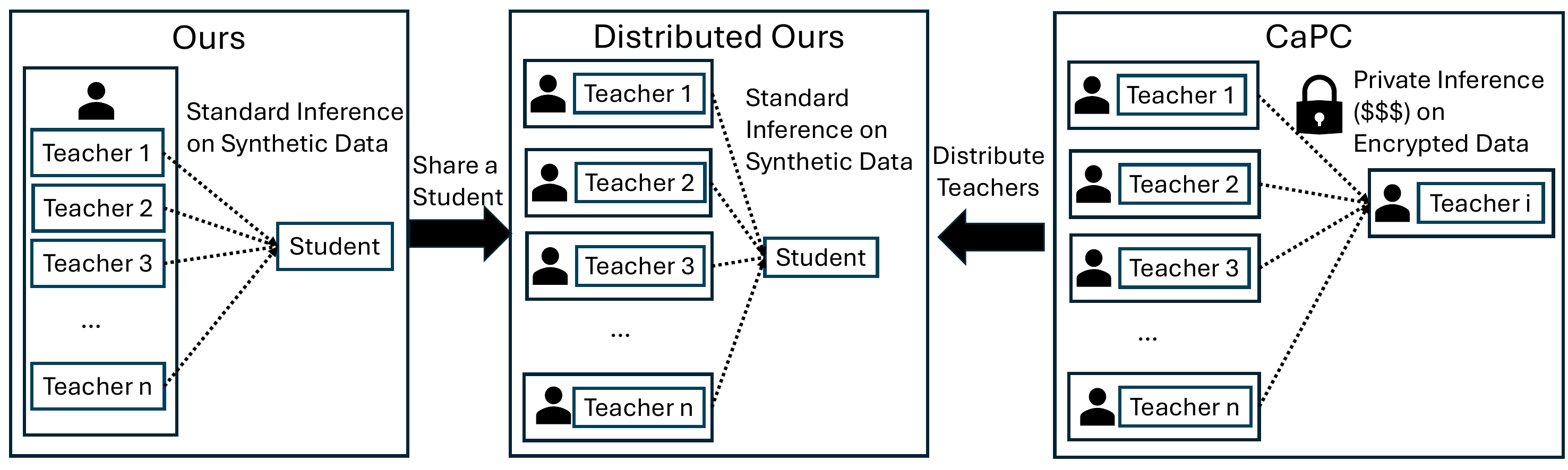}
    \caption{\oursC combines the strengths of both \ours and CaPC frameworks. 
    \oursC follows the approach from CaPC, where \textit{teachers are distributed across many parties}, enabling collaborative learning. While CaPC allows only to improve an individual model for a participating party, \oursC follows the standard PATE, where all the teachers collaborate to train a \textit{shared student} model, thus providing more benefits to all collaborators with a higher overall performance gain. \oursC also solves the other main issue in CaPC, where the teachers perform very costly \textit{private inference on encrypted private data}. Instead, we leverage the non-private synthetic data that are programmatically generated, which allows us to perform efficient standard inference.
    }
    \label{fig:distributed_diet}
\end{figure}

\textbf{Overview.} We present the overview of \oursC and how it combines the strengths of both \ours and CaPC frameworks in~\Cref{fig:distributed_diet}.

\textbf{Protocol.} We present the protocol for \oursC from the CaPC perspective (\Cref{fig:capc_protocol}). In \oursC, in step \encircle{1a} of our protocol, an unlabeled programmatically generated sample $x$ is sent to all collaborating (answering) parties, which in this case act like teachers in PATE; subsequently each of the teachers runs standard inference on the sample $x$. The output logits $\bm L_i$ from the models $\mathcal{M}_i$ in all the answering parties are unencrypted (returned in the plain form). We compute the one-hot-encoding $\bm V_i$ of the logits $\bm L_i$. \encircle{1b} The answering party generates secret shares of the one-hot encoding $\bm V_i$, distributing $\bm s_i$ to the student party and $\hat{\bm s}_i$ to the privacy guardian. \encircle{~2~} The privacy guardian sums $\hat {\bm s}_i$ and adds Gaussian noise for DP. The student party sums $\bm s_i$ from each teacher party $\mathcal{P}_i$. \encircle{~3~} The privacy guardian and the student party run Yao's garbled circuit to obtain argmax of added shares from the student party and the noisy shares from the privacy guardian. The label is returned to the student party, which trains the student model on all the privately labeled data samples $x$.

\textbf{Threat Model.} Our \oursC relies on the same assumptions and threat model as the original CaPC~\citep{capc2021iclr}. We require a semi-trusted party called the privacy guardian, which does not collude with any party. When one or more parties are corrupted, this has no impact on the confidentiality guarantee of the CaPC and \oursC protocol, but the privacy budget $\varepsilon$ will degrade faster because the histogram vote gap of the aggregation mechanism decreases. Unlike in CaPC, the queries in \oursC are not encrypted, and all votes feed one shared student. Collaborating parties may also be competitors, so we allow a party to act maliciously, \eg to degrade the shared student for the others, and to tailor its predictions to the synthetic queries. The queries are generated and issued by the privacy guardian, so no party controls which samples are queried. Each party contributes exactly one vote per query, so a malicious party shifts the vote histogram by at most one vote, which is the sensitivity that Confident-GNMax already accounts for. It can therefore change an answered label only if the noisy vote gap is within one vote, and otherwise mainly causes rejections. Coalitions of colluding parties that jointly manipulate their votes, and poisoning of the parties' private training data~\citep{biggio2012poisoning}, are out of scope, as in CaPC. The current statistics in \oursC are computed per client and not shared between different parties.

\section{Theoretical Intuition}\label{app:theoretical_intuition}

The goal of this section is to provide a theoretical intuition of how the use of the current statistics improves the consensus and performance of the teachers in \ours. Due to the use of the BatchNorm layers, a full theoretical analysis and proof under convexity is impossible. As the BatchNorm is computed over the full batch of samples, its output is no longer convex.

\paragraph{Setup.}
Let $T$ denote the private (target) data distribution and $S$ the synthetic (transfer) distribution. All teachers share the pretrained backbone $\phi$ and differ only in the last-layer weight $w_i$. Let $h(x|T, \mu_T, \sigma_T) \in \mathbb{R}^d$ denote the post-backbone feature of input $x$ of domain $T$, with the running mean $\mu_T$ and variance $\sigma_T^2$~\citep{paper_noise_free_KD}. We treat $h(x)$ as a fixed, data-dependent (deterministic) quantity: it is the embedding the network is supposed to produce. Stochasticity in the analysis comes only from the BN-induced perturbation, not from $h(x)$ itself.

Following \citet{paper_noise_free_KD}, we model a single channel of pre-BN
activations as univariate Gaussian. Under \emph{original} (private-domain) BN
statistics $(\mu_T, \sigma_T)$, evaluating a batch of synthetic inputs $B \sim S$, with batch mean $\mu_S$ and variance $\sigma_S^2$, produces normalized activations
\begin{equation}
    \mathcal{N}\!\left(
        \frac{\mu_S - \mu_T}{\sqrt{\sigma_T^2 + \varepsilon_{\text{bn}}}},\;
        \frac{\sigma_S^2}{\sigma_T^2 + \varepsilon_{\text{bn}}}
    \right).
    \label{eq:original-stats-dist}
\end{equation}
The activation-shift magnitude induced by using original statistics on synthetic inputs is therefore 
\begin{equation}
    \left(\frac{\mu_S - \mu_T}{\sqrt{\sigma_T^2 + \varepsilon_{\text{bn}}}}\right)^{\!2}
    \;+\;
    \left(\frac{\sigma_S}{\sqrt{\sigma_T^2 + \varepsilon_{\text{bn}}}} - 1\right)^{\!2}.
    \label{eq:bn-shift-magnitude}
\end{equation}

Under \emph{current} (synthetic-batch) BN statistics, the normalized activations are approximately $\mathcal{N}(0,1)$ \citep{paper_noise_free_KD}, matching the normalized private-domain activations. The learned BatchNorm parameters $\gamma$ and $\beta$ can thus correctly scale and shift the distribution. This directly follows from the findings of \citet{paper_noise_free_KD}.

The activation shift in \Cref{eq:bn-shift-magnitude} propagates through the whole feature extractor $\phi$ to the input of the linear head. The last-layer weight $w_i$ of teacher $i$ was fine-tuned on top of features produced when private data of distribution $T$ flowed through the backbone with BN behaving as it did at training time, i.e.\ producing approximately $\mathcal{N}(0,1)$ pre-affine activations and, after the learned $\gamma, \beta$, the in-domain feature $h(x \mid T, \mu_T, \sigma_T)$. Under original statistics, the synthetic input $x \sim S$ instead reaches the last layer at the wrong scale and the covariate shift propagates to the teacher output $\arg\max_k [w_i^\top \tilde{h}_i(x)]_k$ and is correspondingly less reliable.

Additionally, the running statistics $\mu_T$ and $\sigma_T$ are inherited from each teacher's disjoint private subset, so each teacher applies slightly different calibrations to the synthetic input. Each $w_i$ therefore receives a slightly different perturbed feature $\tilde{h}_i(x)$. The teachers thus disagree on synthetic queries for two compounding reasons: their last-layer weights $w_i$ already differ, and they receive systematically different inputs to those last layers.

Under \emph{current} statistics, the covariate shift reduces and the activations are approximately the same as the in-domain features. This setting results in the prediction now only depending on the shared backbone $\phi$ and each teacher's own weights $w_i$. The synthetic feature $h(x)$ that reaches the last linear layer is identical across the ensemble. Teachers therefore no longer disagree due to the teacher-dependent BatchNorm shift, but only due to the differences in the last layer weights. We also show this empirically in \Cref{fig:consensus_compare_app}. 

The per-query privacy cost of Confident-GNMax is governed by the gap between the top vote count and the runner-up: a sharper consensus produces a larger gap, which lowers the data-dependent R\'enyi-DP cost charged to that query~\citep{papernot2018scalable}. Per-teacher accuracy rises because each $w_i$ now receives inputs on the scale it was fine-tuned for, increasing $\mathbb{E}[V_{y^\star}(x)]$, the expected number of teachers voting for the correct class $y^\star$. The extra source of inter-teacher disagreement introduced by teacher-specific BatchNorm statistics vanishes, reducing the variability of the vote histogram. The vote count for the correct class is both higher in mean and tighter in distribution, so the gap to the runner-up is larger in expectation reducing the per-query privacy cost.

\end{document}